\pdfoutput=1
\documentclass[11pt,letterpaper]{article}

\usepackage[T1]{fontenc}
\usepackage[utf8]{inputenc}
\usepackage[letterpaper,top=1in,bottom=1in,left=1.15in,right=1.15in,headheight=15pt,headsep=0.25in,footskip=0.35in]{geometry}
\usepackage{amsmath}
\usepackage{newtxtext}
\usepackage{newtxmath}
\usepackage[scaled=0.90]{newtxtt}
\usepackage[scaled=0.92]{helvet}
\usepackage{microtype}
\usepackage{graphicx}
\usepackage{booktabs}
\usepackage{array}
\usepackage{xcolor}
\usepackage{fancyhdr}
\usepackage{titlesec}
\usepackage[font=small,labelfont=bf,labelsep=period,justification=justified,singlelinecheck=false]{caption}
\usepackage[round]{natbib}
\PassOptionsToPackage{hyphens}{url}
\usepackage[pdfencoding=auto,psdextra,colorlinks=true,linkcolor=linknavy,citecolor=linknavy,urlcolor=linknavy,bookmarksnumbered=true,bookmarksopen=true]{hyperref}

\definecolor{linknavy}{HTML}{164A7A}
\definecolor{mutedgray}{HTML}{4A5560}
\definecolor{rulegray}{HTML}{C8D0D8}

\hypersetup{
  pdftitle={When Less Generalizes Better: Walking Speed, Motion Representations and Clinical Meaning in Cross-Cohort Gait Grading},
  pdfauthor={Ali Amini, Irfan Abbas, Ameer Hamza, Ali Beikmohammadi, Rytis Maskeli{\=u}nas, Robertas Dama{\v{s}}evi{\v{c}}ius},
  pdfsubject={},
  pdfkeywords={Clinical gait assessment; Walking speed; Motion representations; Cross-cohort generalization; Parkinsonian gait; Clinical label provenance; CARE-PD},
  pdfcreator={LaTeX with hyperref}
}



\titleformat{\section}{\large\bfseries}{\thesection.}{0.55em}{}
\titlespacing*{\section}{0pt}{1.5ex plus 0.4ex minus 0.2ex}{0.75ex plus 0.2ex}
\titleformat{\subsection}{\normalsize\bfseries}{\thesubsection.}{0.5em}{}
\titlespacing*{\subsection}{0pt}{1.2ex plus 0.3ex minus 0.2ex}{0.5ex plus 0.15ex}
\titlespacing*{\paragraph}{0pt}{0.9ex plus 0.2ex minus 0.1ex}{0.6em}

\fancypagestyle{plain}{%
  \fancyhf{}%
  \fancyfoot[C]{\small\thepage}%
}

\newcommand{\SP}{S{+}P}
\newcommand{\SK}{S{+}K}
\newcommand{\SD}{S{+}D}
\newcommand{\Salt}{S_{\mathrm{alt}}}
\newcommand{\SLR}{S_{\mathrm{LR}}}
\newcommand{\FU}{F_U}

\begin{document}
\thispagestyle{plain}

\begin{center}
  {\color{rulegray}\hrule height 1.0pt}
  \vspace{1.1em}
  {\fontsize{15}{19}\selectfont\bfseries
    When Less Generalizes Better: Walking Speed, Motion Representations and Clinical Meaning in Cross-Cohort Gait Grading\par}
  \vspace{0.95em}
  {\normalsize
    Ali Amini$^{1}$,\; Irfan Abbas$^{1}$,\; Ameer Hamza$^{1}$,\\[0.25em]
    Ali Beikmohammadi$^{2}$,\; Rytis Maskeli{\=u}nas$^{1}$,\; Robertas Dama{\v{s}}evi{\v{c}}ius$^{1}$\par}
  \vspace{0.65em}
  {\small\color{mutedgray}
    $^{1}$Centre of Real Time Computer Systems, Kaunas University of Technology, Kaunas, Lithuania\\[0.15em]
    $^{2}$Department of Computer and Systems Sciences, Stockholm University, Stockholm, Sweden\par}
  \vspace{0.9em}
  {\color{rulegray}\hrule height 0.5pt}
\end{center}
\vspace{0.45em}

\begin{list}{}{\setlength{\leftmargin}{0.32in}\setlength{\rightmargin}{0.32in}\setlength{\topsep}{0pt}\setlength{\partopsep}{0pt}}
\item\relax
\begin{center}\vspace{-0.4em}{\normalsize\bfseries Abstract}\vspace{0.35em}\end{center}
\small\noindent
Rich motion representations have expanded the possibilities of automated clinical gait assessment, yet their value for generalization across heterogeneous clinical cohorts remains unclear. We investigate the relationship between representation complexity, cross-cohort predictive performance and clinical measurement using four CARE-PD cohorts comprising 2,953 walks from 110 participants.
A four-grade predictor based solely on walking speed achieved an official CARE-PD macro-F1 of 0.544, exceeding reported scores for several advanced approaches, including STRIDE (0.4425) and the concept-only BioGait classifier (0.502), in descriptive benchmark comparisons. In the primary three-grade analysis of 2,908 walks from 107 participants, matched leave-one-cohort-out evaluation with source-only model selection yielded a macro-F1 of 0.596 for walking speed alone and 0.412 when combined with pose summaries (paired difference $-0.183$, 95\% CI [$-0.240$, $-0.127$]). This pattern persisted across established motion architectures, advanced biomechanical descriptors, hyperparameter searches and complementary performance metrics.
Our movement-product analysis established the robustness of the primary finding to speed-source substitution while revealing the influence of upstream motion processing on cross-cohort performance. Clinical-label provenance further revealed that 781 walks in BMCLab corresponded to 42 clinical rating cells, demonstrating the importance of aligning predictive evaluation with the underlying clinical measurement unit.
Together, these findings establish walking speed as a strong empirical reference for clinical gait grading and highlight the importance of transferable predictive information, movement-data provenance and the clinical meaning of prediction targets for cross-cohort generalization.
\par\medskip
{\raggedright\noindent\textbf{Keywords:}\enspace Clinical gait assessment; Walking speed; Motion representations; Cross-cohort generalization; Parkinsonian gait; Clinical label provenance; CARE-PD\par}
\end{list}

\vspace{0.55em}
{\color{rulegray}\hrule height 0.4pt}
\vspace{0.35em}

\section{Introduction}\label{sec:intro}

Walking speed is a fundamental indicator of gait impairment and an explicit component of established clinical gait assessments~\citep{goetz2008mds,fahn1987updrs}. Advances in three-dimensional body-motion reconstruction and machine learning have made it possible to characterize gait through much richer representations, including joint coordination, asymmetry, temporal dynamics and biomechanical descriptors. As these representations are increasingly used to develop automated gait-grading models, an important question is whether they provide additional predictive information beyond walking speed when transferred across clinical cohorts.

Cross-cohort gait grading involves more than transferring a predictive model between recording environments. Movement representations may differ because of acquisition systems and upstream processing, even when derived from the same recording. Clinical grades may also originate from different assessment procedures, instruments and rating occasions. A model can therefore encounter variation in both the representation of movement and the clinical meaning of its prediction target.

We investigate these issues using the four labelled cohorts of the CARE-PD dataset~\citep{adeli2025carepd}, comprising 2,953 walks from 110 participants, with 2,908 walks from 107 participants in the primary three-grade analysis. The methodological novelty of this study lies in integrating matched cross-cohort evaluation of the incremental value of motion representations with an examination of the provenance of both movement data and clinical prediction targets. This integration enables us to investigate not only whether richer representations improve predictive performance beyond walking speed, but also how the processing of movement data and the underlying clinical measurement units shape the interpretation of cross-cohort generalization. We extend this investigation to established motion-modelling architectures, advanced biomechanical descriptors, source-only hyperparameter optimization, and alternative ordinal decision strategies.

We address three research questions.

\textbf{(Q1)} Do richer motion representations improve cross-cohort prediction of released gait grades beyond a matched walking-speed baseline?

\textbf{(Q2)} How does the provenance and processing of movement representations affect this comparison?

\textbf{(Q3)} What clinical outcome does walk-level prediction of released gait grades represent when assessment procedures and rating units differ across cohorts?

This study makes three contributions.

(i) \emph{Matched evaluation of incremental cross-cohort transfer (Q1):} a systematic comparison of walking speed, engineered motion features, established motion models and their fusion, complemented by hyperparameter optimization, ordinal prediction strategies and clinically relevant performance metrics.

(ii) \emph{Movement-product provenance and representation comparability (Q2):} a record-level examination of the available movement products, a matched sensitivity analysis using original-trajectory speed, and an evaluation of a pretrained motion encoder against speed derived from the same input representation.

(iii) \emph{Clinical-label provenance and evaluation units (Q3):} an examination of the clinical instruments, rated objects and assessment occasions underlying released gait grades, together with an evaluation at the clinical rating unit where the necessary identifiers are available.

\subsection*{Generalizable Insights about Machine Learning in the Context of Healthcare}

First, the incremental value of a complex representation should be evaluated against a strong, clinically relevant baseline under comparable model-selection and transfer conditions. Second, movement-product provenance is an integral part of the input definition, because upstream processing can affect predictive performance even for the same recording. Third, the clinical meaning of a prediction depends on the unit and procedure through which its target was assigned. Together, these principles connect representation learning, cross-cohort generalization and clinical measurement in the evaluation of healthcare prediction models.

\section{Related work}

CARE-PD provides anonymized SMPL~\citep{loper2015smpl} representations from nine cohorts across eight clinical centres, enabling the evaluation of motion-based models across heterogeneous clinical populations~\citep{adeli2025carepd}. Its benchmark examines pretrained motion representations alongside traditional gait descriptors. Subsequent studies have investigated representation learning, prediction aggregation, calibration and biomechanical feature integration~\citep{shen2026aggregate,caiola2026more,mohammadi2026stride,biogait2026}. Walking speed is already included among the features of several gait-grading approaches~\citep{adeli2025carepd,filtjens2026assessment}, making it a natural reference for assessing the incremental value of richer representations.

Recent CARE-PD studies highlight the importance of both speed-related information and cohort heterogeneity. \citet{caiola2026more} found that the predictive performance of motion representations decreased substantially after matching walks for speed. \citet{shen2026aggregate} demonstrated that handcrafted gait features contain substantial cohort-identifying information. STRIDE~\citep{mohammadi2026stride} incorporates biomechanical descriptors through a gated prediction pathway, while BioGait~\citep{biogait2026} uses biomechanical measurements to guide the adaptation of pretrained motion features. These approaches motivate a complementary evaluation of how much predictive information complex motion representations contribute beyond a matched speed-only baseline.

Domain generalization research emphasizes the relationship between model-selection procedures and performance on unseen environments~\citep{gulrajani2021search,krueger2021rex}. In healthcare, differences between internal and external evaluation and between record-wise and participant-wise validation can substantially affect performance estimates~\citep{zech2018variable,saeb2017need,sifat2026participant}. CARE-PD also evaluates pretrained encoders such as MoMask~\citep{guo2024momask,adeli2025carepd,carepd2025code}, whose inputs follow representation-specific processing pipelines. Our study connects these issues through matched source-cohort model selection and explicit comparisons of the movement products from which predictive features are derived.

Clinical gait assessment incorporates several aspects of movement, including walking speed, stride characteristics and gait impairment~\citep{goetz2008mds,fahn1987updrs}. When clinical datasets are combined, differences in assessment procedures and the assignment of grades to repeated recordings can influence what a prediction model learns. The present study brings clinical-label provenance into cross-cohort evaluation by examining how released gait grades relate to their original clinical assessments and how performance changes when predictions are evaluated at the corresponding rating unit.

\section{Clinical data and prediction target}\label{sec:data}
\subsection{Cohorts, walks and units of analysis}
We analyzed the four CARE-PD cohorts with publicly available gait-severity annotations: 3DGait~\citep{wang2023video}, BMCLab~\citep{shida2023public}, PD-GaM~\citep{dadashzadeh2024pecop,adeli2026gaitgen} and T-SDU-PD~\citep{adeli2025carepd}. Dataset version and provenance are specified in the Data and ethics statement.
We consider two gait-grading tasks. The primary three-grade task uses grades $\{0,1,2\}$, comprising 2,908 walks from 107 participants (Table~\ref{tab:cohorts}). The four-grade task retains all 2,953 labelled walks from 110 participants, including the 45 walks with grade 3. For comparison with the CARE-PD benchmark~\citep{adeli2025carepd}, we also evaluate macro-F1 over grades 0--2 on the full labelled test set.
We distinguish three units: the walk, which is the prediction input; the participant, which defines grouping and uncertainty; and the clinical rating occasion, at which a grade was assigned and which is not consistently observable across the four released cohorts.
The cohort, not the walk, is the outer transfer unit, and each cohort bundles a recording site, a capture system, a clinical population and a rating procedure.
Of the 107 participants, 60 have eligible walks with more than one grade, so repeated walks are neither independent participants nor necessarily independent rating occasions.

\begin{table}[t]
\centering\footnotesize
\caption{The four labelled cohorts. Counts refer to the three-grade task (grades 0--2). The four-grade task includes all 110 participants and 2,953 labelled walks. ``Rated object'' is what the cited sources document as graded; Figure~\ref{fig:rated} and Table~\ref{tab:provenance} give the rating provenance. Sources are listed per cohort and claim below the table.}
\label{tab:cohorts}
\begin{tabular}{@{}l>{\raggedright\arraybackslash}p{0.15\textwidth}>{\raggedright\arraybackslash}p{0.29\textwidth}rr>{\raggedright\arraybackslash}p{0.235\textwidth}@{}}
\toprule
Cohort & Capture & Population and setting & Part. & Walks & Rated object\\
\midrule
3DGait & RGB video, monocular reconstruction & Alzheimer's disease, dementia with Lewy bodies and controls; instrumented walkway & 40 & 80 & a video recorded during a gait examination\\
BMCLab & optical motion capture & Parkinson's disease; ON and OFF medication & 23 & 781 & a live examination at the start of each medication session\\
PD-GaM & RGB video, monocular reconstruction & Parkinson's disease; gait-task videos from repeated visits & 30 & 1,666 & a whole gait-task video, turns included\\
T-SDU-PD & RGB video, ceiling camera & dementia-unit inpatients during changes in antipsychotic treatment & 14 & 381 & one recorded walking bout per day, scored from video\\
\midrule
Total & & & 107 & 2,908 & \\
\bottomrule
\end{tabular}
\par\smallskip
\parbox{\textwidth}{\raggedright\scriptsize\textit{Sources.} Capture and reconstruction: \citet{adeli2025carepd}. Population, setting and rated object: 3DGait, \citet{wang2023video}; BMCLab, \citet{shida2023public}; PD-GaM, population and visits \citet{dadashzadeh2024pecop}, rated object \citet{adeli2026gaitgen}; T-SDU-PD, population, setting and one bout per day \citet{sabo2020assessment}, scoring from video \citet{sabo2022estimating}.}
\end{table}

\subsection{Three movement products of one recording}\label{sec:products}
CARE-PD provides several processed representations of the same gait recordings. We distinguish three motion products in the following analyses.
The \emph{original files} are the publishers' annotated SMPL files, which hold body pose, root trajectory and the original grade annotations.
The \emph{canonical files} (release 4.0) re-express these fits in a canonical frame; every scored comparison uses them unless stated otherwise.
The \emph{legacy encoder inputs} of releases 1.0--1.3 are files in the 263-dimensional HumanML3D format expected by the MoMask encoder~\citep{guo2024momask,carepd2025code}; only one exploratory probe uses them.
The transformation from the original to the canonical files is undocumented. Section~\ref{sec:lineage} examines agreement between the three movement products.
Three walk totals appear in what follows: the 2,953 labelled records (grades 0--3) used in the record-level audit and four-grade evaluation, the 2,908 eligible walks of the three-grade task, and the 2,906 eligible walks present in the legacy encoder inputs.

\subsection{What a released grade is: rated object, occasion and instrument}\label{sec:target}
\begin{figure}[t]
\centering
\includegraphics[width=\textwidth]{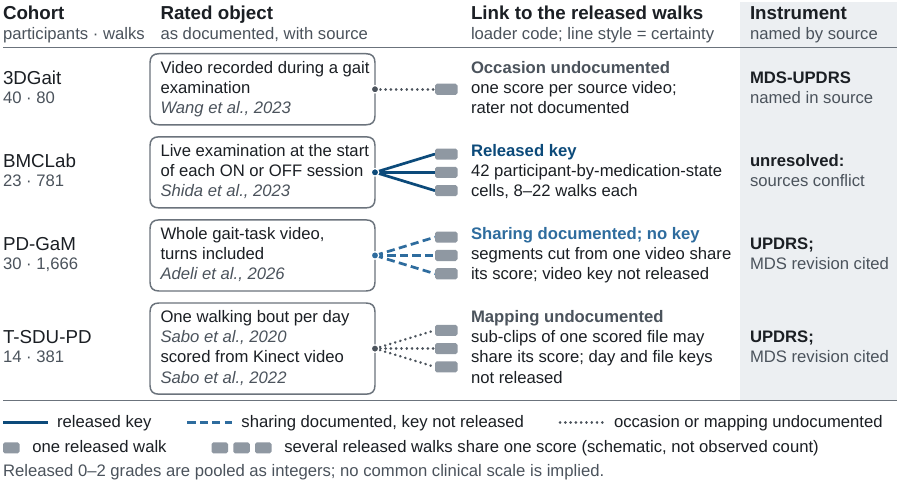}
\caption{\textbf{What was rated: grading source versus released walk samples.} Each card gives the rated object and its documenting source; for T-SDU-PD, one bout per day is documented by \citet{sabo2020assessment} and scoring from Kinect video by \citet{sabo2022estimating}. Line style shows how a released walk traces to its rating occasion: solid, a released key (BMCLab, 42 participant-by-medication-state cells); dashed, score sharing documented in public loader code~\citep{carepd2025code}, no released key; dotted, mapping or occasion undocumented. Multiple walk glyphs are schematic, not observed counts. The instrument is a separate uncertainty; no common clinical scale is implied.}
\label{fig:rated}
\end{figure}

The prediction target is the \emph{released categorical gait grade}; its clinical comparability across cohorts is examined below.
In the release, an integer grade appears on each exported walk.
Which independently rated clinical occasion lies behind a walk, and how ratings were mapped to extracted walks, is known only where source documentation and released keys support it (Figure~\ref{fig:rated}; Table~\ref{tab:provenance}).
BMCLab is the only cohort with such a key: its 781 eligible walks come from 23 participants and 42 participant-by-medication-state rating cells of 8 to 22 walks each, and each cell's grade comes from a live examination at the start of that session, before the walks were recorded~\citep{shida2023public}.
In the other cohorts a grade belongs to a whole gait-task video (PD-GaM), to one recorded bout per day (T-SDU-PD) or to one source video with an undocumented rater (3DGait), and is shared by the walks cut from it (Appendix~\ref{app:provenance}).
The public legacy CARE-PD loaders read these scores from the publishers' original annotated files and cast them to integers without recoding~\citep{carepd2025code}.
The record-level comparison in Section~\ref{sec:lineage} establishes that the released canonical files preserve the original labels; the clinical item, rated object and occasion require separate provenance evidence.

The two gait items that the grades may come from both include speed: MDS-UPDRS item 3.10 mentions stride speed~\citep{goetz2008mds,ninds2014gaitscore}, and original UPDRS item 29 anchors score 1 at ``walks slowly''~\citep{fahn1987updrs,va2026updrs}, so some agreement between speed and grade is built in.
CARE-PD states that its cohorts mix the two rubrics~\citep{adeli2025carepd}, and the cohort sources name the instrument inconsistently (Appendix~\ref{app:provenance}).
The BMCLab instrument therefore remains unresolved, and we located no item-level crosswalk between the two gait items.
We used the released integer grades without cross-instrument recoding; consequently, neither the three-grade nor the four-grade task assumes a clinically validated common severity scale across cohorts.

\subsection{Speed proxy and motion features}\label{sec:features}
For a walk of $T$ frames recorded at $f$ frames per second, let $\tilde{\mathbf{x}}_t$ be the planar root $(x,z)$ translation after an edge-padded moving average of $\max(1,\mathrm{round}(f/2))$ frames.
The speed proxy is
\begin{equation}
S=\frac{\sum_{t=1}^{T-1}\lVert\tilde{\mathbf{x}}_{t+1}-\tilde{\mathbf{x}}_t\rVert_2}{T/f}.
\end{equation}
Its units are those of the files and have not been verified as metres per second.
$S$ is computed from the canonical files; the same formula applied to the original trajectories ($S_{\mathrm{orig}}$) or to the legacy encoder inputs ($S_{\mathrm{in}}$) gives related but not identical quantities (Sections~\ref{sec:lineage} and~\ref{sec:probe}).
RGB trajectories come from monocular reconstruction~\citep{adeli2025carepd} and the released body-shape parameters are zeros~\citep{carepd2026card}, so $S$ is not normalized for stature.
The other inputs are duration $D=T/f$; $P$, 138 within-walk pose summaries (standard deviation and 95th-minus-5th percentile of 69 raw axis-angle components, excluding root orientation and translation, with no wrapping or smoothing); $K$, 21 kinematic summaries (joint-pair amplitude, asymmetry and angular speed, stride frequency and regularity, vertical bob, sway and trunk statistics, with no speed, path or duration term); and the concatenations $\SP$, $\SK$ and $\SD$.

We also evaluated a set of 23 biomechanical descriptors, denoted by $B$, comprising leg-length-normalized joint geometry, step and arm-swing characteristics, relative thorax--pelvis rotations, inter-segment coordination and stride regularity. These descriptors were derived from the canonical SMPL pose using a neutral body template, without root translation or explicit foot-contact detection. Of the 25 predefined descriptors, 23 satisfied a label-free missingness criterion across the four cohorts. We evaluated $B$ both alone and in combination with speed ($S{+}B$).

A sensitivity arm $\Salt$ (with $\Salt{+}P$) uses the median frame-to-frame step of fully covered windows.
Two transductive arms, $S_z$ and $S_z{+}P_z$, median/IQR-scale each column within a cohort using that cohort's unlabelled walks, including the held-out one, and are therefore diagnostic, not deployable.
The small sequence and graph models are specified in Appendix~\ref{app:specs}.

We additionally evaluated four established motion-modelling approaches: CTR-GCN~\citep{chen2021ctrgcn}, SkateFormer~\citep{do2024skateformer}, MotionBERT~\citep{zhu2023motionbert} and MultiROCKET~\citep{tan2022multirocket}. CTR-GCN and SkateFormer were trained from scratch using 24-joint sequences obtained by forward kinematics of the canonical SMPL pose, including joint and bone representations and their temporal differences. MotionBERT used orthographic two-dimensional projections of 17 Human3.6M joints derived from the canonical SMPL meshes, with a fixed 45-degree viewing angle; both fine-tuned and frozen-backbone variants were evaluated. MultiROCKET was applied to the flattened non-root joint trajectories, followed by a class-weighted ridge classifier. Each approach was evaluated as a stand-alone predictor and in combination with the walking-speed proxy.

\section{Evaluation design}\label{sec:design}

\subsection{The matched source-only comparison}
\begin{figure}[t]
\centering
\includegraphics[width=\textwidth]{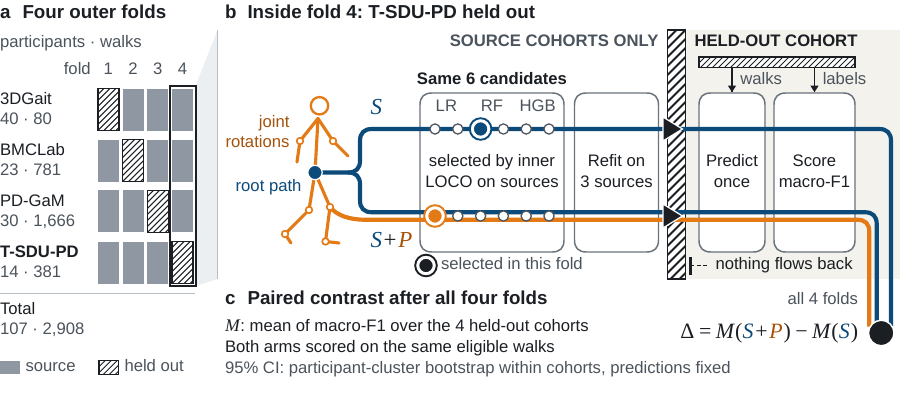}
\caption{\textbf{The matched source-only protocol for the primary three-grade analysis.} (a) Each cohort is held out once (hatched) while the other three are sources (gray); counts are eligible participants $\cdot$ walks, and walks are repeated measurements, not independent clinical ratings. (b) Fold 4: each arm selects one of the same six candidates by inner validation on the sources (filled markers), refits on all sources and predicts the held-out walks once; held-out labels serve only for scoring. (c) $\Delta=M(S{+}P)-M(S)$ is paired on identical walks; its 95\% interval resamples participants within held-out cohorts (2,000 draws, predictions fixed). The walker is schematic.}
\label{fig:protocol}
\end{figure}

We use leave-one-cohort-out (LOCO) evaluation: models are fitted on three cohorts and evaluated on the fourth, once for each held-out cohort (Figure~\ref{fig:protocol}). Performance is computed separately for each held-out cohort and then averaged with equal cohort weights, irrespective of the number of walks.

The primary outcome of the matched three-grade analysis is $M$, the mean walk-level macro-F1 over grades 0--2, evaluated on the 2,908 eligible walks. For benchmark comparisons, we additionally report the CARE-PD macro-F1 over grades 0--2 on the full set of 2,953 labelled walks, averaging only grades 0--2 present in the true labels of each cohort. All labelled test walks, including those with grade 3, are retained when computing the confusion counts for the evaluated grades.

For four-grade classification, we report both union macro-F1, which averages over the union of grades present in the true or predicted labels of each cohort, and fixed-label macro-F1 over grades 0--3, assigning zero to a class when its F1 denominator is zero. We distinguish these evaluation conventions throughout the results. We also report cohort-specific estimates where appropriate.
As a reference, $\FU=\tfrac14\sum_k\tfrac13\sum_c 2p_{kc}\tfrac13/(p_{kc}+\tfrac13)$ is the large-sample expected $M$ of a uniform guesser at held-out class shares $p_{kc}$ of grade $c$ in cohort $k$; it is a plug-in reference, not a bound on trained models.

To account for class imbalance and the ordinal nature of gait grades, we additionally evaluate balanced accuracy (BA), quadratic weighted kappa (QWK), ordinal mean absolute error (MAE), and grade-specific sensitivity. Balanced accuracy is the mean recall over grades present in the true labels, while QWK measures agreement with quadratic penalties for disagreement between grades. Ordinal MAE measures the absolute prediction error in grade steps, and grade-specific sensitivity is the proportion of walks of a given true grade that are correctly classified. Higher BA, QWK and sensitivity and lower MAE indicate better performance. These complementary metrics are calculated from the same held-out predictions, with cohort-level estimates averaged equally; grade-specific sensitivity is averaged over cohorts containing the corresponding true grade.

\begin{table}[tb]
\centering\footnotesize\setlength{\tabcolsep}{4pt}
\caption{Overview of the analyses, their use of held-out-cohort information, and their evidential roles. All analyses draw on the same four cohorts; the sequence of analyses is documented in Table~\ref{tab:registry}.}
\label{tab:map}
\begin{tabular}{@{}l>{\raggedright\arraybackslash}p{0.33\textwidth}>{\raggedright\arraybackslash}p{0.24\textwidth}>{\raggedright\arraybackslash}p{0.22\textwidth}l@{}}
\toprule
Q & Analysis & Protocol class & Status & Section\\
\midrule
Q1 & Matched comparison of $S$ and $\SP$ (also $K$, $\SK$) & source-only & primary; specified after precursor results & \ref{sec:primary}\\
Q1 & Initial fixed-logistic comparison (H1, H2) & source-only & prespecified before any score & \ref{sec:primary}\\
Q1 & Noise, permuted-pose and cutpoint controls & source-only, transductive or label-optimized in-sample, by row & exploratory & \ref{sec:explain}\\
Q1 & Learned sequence and graph models; residual corrections & source-only & exploratory & \ref{sec:explain}\\
Q1 & Within-cohort validation & target-supervised within-cohort & exploratory & \ref{sec:transfer}\\
Q1 & Cohort identification from the inputs & descriptive; no grade used & exploratory & \ref{sec:transfer}\\
Q1 & Established motion models, hyperparameter tuning and advanced biomechanics & source-only fitting; label-free descriptor screening & extended comparison & \ref{sec:deep}\\
Q1 & Three- and four-grade speed benchmarks, ordinal optimization and alternative objectives & source-only; external reported references & extended comparison & \ref{sec:benchmark}\\
Q1 & Full-population benchmark evaluation of three-grade predictors & source-only fitting & sensitivity analysis & \ref{sec:benchmark}\\
Q2 & Record-level comparison of the three products & data provenance (no model fitted) & descriptive & \ref{sec:lineage}\\
Q2 & Speed from the original trajectories & source-only & post hoc; rule fixed before scoring & \ref{sec:lineage}\\
Q2 & Frozen pretrained-encoder probe & source-only & exploratory; comparator amended before labels were read & \ref{sec:probe}\\
Q3 & Rating-provenance documentation audit & sources and loader code only & audit & \ref{sec:target}\\
Q3 & Re-scoring at BMCLab rating cells & re-scoring of primary predictions & exploratory & \ref{sec:occasion}\\
\bottomrule
\end{tabular}
\end{table}

Six fixed scikit-learn~\citep{pedregosa2011scikit} candidates were standard-scaled and fitted with class-balanced walk weights: logistic regression ($C=1$ and $0.01$), random forests (minimum leaf size 25 and 5) and histogram gradient boosting (7 leaves and 200 iterations; 15 leaves and 100 iterations).
For each arm and outer fold, every candidate was scored by inner LOCO over the three source cohorts, and the best was refit on all three and predicted the held-out cohort once.
In the primary matched comparison, model selection, scaling and fitting used source cohorts only. The explicitly transductive arms additionally used unlabelled held-out features for scaling.
The primary contrast is $\Delta=M(\SP)-M(S)$ on identical walks.

For the established motion-modelling approaches, training epochs or classifier penalties were selected by inner LOCO validation. In the reference fusion experiments, out-of-fold predictions from the motion models were combined with the speed proxy, using the downstream learner configuration selected for the speed-only predictor. We additionally conducted bounded source-only hyperparameter searches for the motion models and fusion pipelines.

For the advanced biomechanical descriptors, we compared speed-only, biomechanics-only and combined predictors using the same extended grid of 12 candidate configurations. Model selection and fitting were restricted to the source cohorts, following the label-free descriptor screening described in Section~\ref{sec:features}.

The initial analysis tested whether speed exceeded the uniform reference (H1) and whether adding pose improved performance over speed alone (H2), using standardized inputs and class-balanced logistic regression ($C=1$). Both hypotheses required an improvement of at least 0.05 with a lower 95\% confidence bound above zero. Following the initial analysis, we extended the comparison to six candidate learners. Before scoring this primary comparison, we required an incremental macro-F1 of at least 0.05, a lower 95\% confidence bound above zero and a non-negative difference in at least two cohorts (Table~\ref{tab:registry}). These margins are study-specific decision thresholds.

In a post hoc benchmark extension, selected engineered-feature and MultiROCKET predictors trained on grades 0--2 were evaluated on all 2,953 labelled walks under the official CARE-PD scoring convention. The additional 45 grade-3 walks were used exclusively as held-out test inputs, without contributing to preprocessing-statistic estimation, model selection or fitting. Eleven of thirteen configurations satisfied the predefined prediction-reproduction criterion of identical predicted classes and probability discrepancies within $10^{-9}$ on the original 2,908 walks.

For speed-based ordinal prediction, we evaluated ordinal regression, ordered decision thresholds, probability calibration, and alternative class and cohort weighting strategies. We also examined selection objectives based on macro-F1, QWK, ordinal MAE, BA, worst-grade sensitivity and a joint multi-objective criterion. Candidate selection, calibration and threshold estimation used nested source-cohort validation. Comparisons with the original candidate pool under the same objectives assessed the contribution of the extended model family.

Additional null and secondary comparisons are detailed in Appendix~\ref{app:extra}.

\subsection{Uncertainty and scope}
Paired comparisons use a participant-cluster bootstrap within each held-out cohort with predictions held fixed. The original matched comparisons use 2,000 draws, the diagnostic controls use 500 draws, and the BMCLab rating-cell analysis uses 1,000 participant draws. The extended motion-model, biomechanical, benchmark and ordinal optimization analyses use 50,000 draws for their principal walk-level comparisons.

The intervals describe variation from resampling participants conditional on the four observed cohorts and the fitted models. They exclude uncertainty from model refitting and sampling new institutions. For specified families of contrasts, we report simultaneous confidence intervals using Bonferroni adjustment; other intervals are unadjusted. The relevant bootstrap design and multiplicity adjustment are stated with each comparison.

\subsection{Analytical comparisons and information access}\label{sec:design-diag}
Table~\ref{tab:map} distinguishes the evaluated hypotheses by their use of held-out-cohort information and by the strength of inference they support. Detailed procedures are provided in Appendix~\ref{app:specs}.
Cross-cohort transfer is evaluated using models selected and fitted on the source cohorts. Transductive comparisons additionally use unlabelled held-out-cohort features, whereas label-optimized threshold comparisons use held-out outcomes and provide descriptive in-sample references rather than deployable performance estimates. Within-cohort analyses fit models using participants from the evaluation cohort. Movement-product comparisons characterize the data rather than predictive performance.

\section{Results}\label{sec:results}

\begin{table}[tb]
\centering\footnotesize\setlength{\tabcolsep}{5pt}
\caption{Four-cohort mean macro-F1 $M$ and paired contrasts [95\% participant-cluster bootstrap CI, 2,000 draws, predictions fixed]. Right column: the primary, source-selected comparison; left column: the fixed-logistic precursor. $\FU$: expected uniform guesser; $C$: training-majority constant (neither is fitted to the held-out cohort). $\dagger$: transductive (unlabelled held-out walks used for scaling). $\ddagger$: fixed-logistic value from the source-selected analysis's refit.}
\label{tab:main}
\begin{tabular}{@{}lll@{}}
\toprule
Arm & Fixed logistic regression & Source-selected (six candidates)\\
\midrule
$\FU$ & 0.323 [0.306, 0.326] & same\\
$C$ & 0.176 [0.144, 0.205] & same\\
$S$ & 0.517 [0.447, 0.568] & 0.596 [0.521, 0.652]\\
$D$ & 0.346 [0.298, 0.386] & 0.315 [0.265, 0.357]\\
$P$ & 0.299 [0.253, 0.341] & 0.269 [0.225, 0.304]\\
$\SP$ & 0.426 [0.371, 0.468] & 0.412 [0.353, 0.453]\\
$K^\ddagger$ & 0.258 [0.212, 0.293] & 0.326 [0.274, 0.364]\\
$\SK^\ddagger$ & 0.333 [0.266, 0.386] & 0.468 [0.394, 0.522]\\
$S_z^\dagger$ & 0.569 [0.501, 0.623] & 0.537 [0.467, 0.589]\\
$S_z{+}P_z^{\dagger\ddagger}$ & 0.466 [0.403, 0.511] & 0.555 [0.483, 0.610]\\
\midrule
$S-\FU$ & $+0.194$ [0.134, 0.247] & $+0.273$ [0.207, 0.332]\\
$\SP-S$ & $-0.091$ [$-0.140$, $-0.039$] & $-0.183$ [$-0.240$, $-0.127$]\\
\bottomrule
\end{tabular}
\end{table}
\subsection{Q1: Does pose add to a matched speed control in a held-out cohort?}\label{sec:primary}
\begin{figure}[tb]
\centering
\includegraphics[width=\textwidth]{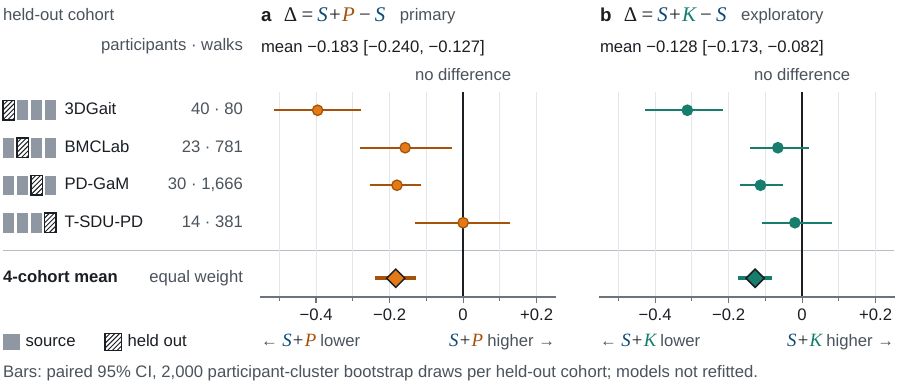}
\caption{\textbf{Adding motion summaries to the speed proxy did not improve held-out macro-F1.} Each row is one leave-one-cohort-out fold: models were selected and fitted on three source cohorts (gray) and scored once on the held-out cohort (hatched). Points show the paired difference in walk-level macro-F1 between speed plus pose summaries ($S{+}P$) and speed alone ($S$) in (a), and speed plus kinematic summaries ($S{+}K$, exploratory) in (b); diamonds give the equal-weight four-cohort mean. Bars are 95\% participant-cluster bootstrap intervals with predictions fixed; they exclude model refitting and do not describe unseen cohorts.}
\label{fig:cohort}
\end{figure}

No incremental benefit was observed.
Under source-only selection (Table~\ref{tab:main}; Figure~\ref{fig:cohort}a), the speed-only classifier reaches a mean macro-F1 of 0.596 (a uniform guesser is expected to reach 0.323); adding 138 pose summaries under the same candidate pool lowers it to 0.412 (paired difference $-0.183$, 95\% participant-cluster bootstrap interval [$-0.240$, $-0.127$]).
Pose summaries alone reached 0.269, below the uniform reference.
The separation persisted across all six candidates: $S$ ranged from 0.506 to 0.596 and $\SP$ from 0.236 to 0.426, so every speed-only candidate scored above every pose-augmented one. The source-selected $S$ also matched the best fixed-candidate held-out score.
Kinematic summaries behaved like pose summaries ($\SK$ 0.468 against 0.596; Figure~\ref{fig:cohort}b, exploratory).

The deficit was not confined to macro-F1. On the same held-out predictions, adding pose reduced balanced accuracy by 0.154 (95\% CI [$-0.205$, $-0.097$]) and QWK by 0.247 (95\% CI [$-0.316$, $-0.181$]), while increasing ordinal MAE by 0.233 grade steps (95\% CI [$+0.155$, $+0.317$]). Sensitivity decreased for grade 0 by 0.20 (95\% CI [$-0.27$, $-0.12$]) and for grade 1 by 0.25 (95\% CI [$-0.35$, $-0.14$]), whereas the change for grade 2 was statistically unresolved ($-0.02$, 95\% CI [$-0.11$, $+0.08$]). These paired comparisons use the original 2,000 participant-cluster bootstrap draws. Table~\ref{tab:clinical} reports the corresponding absolute performance metrics.

Adding pose reduced performance in three held-out cohorts and produced a tie in T-SDU-PD (Figure~\ref{fig:cohort}a; Table~\ref{tab:site}). Although 3DGait contributed 54\% of the mean reduction, the point difference remained negative when averaging the other three held-out cohorts ($-0.113$) and when averaging the two Parkinson's disease cohorts ($-0.169$). The negative direction also persisted under participant weighting and across learner families (Appendix~\ref{app:extra}).

The initial fixed-logistic comparison supported H1 but not H2, with macro-F1 scores of 0.517 for speed alone and 0.426 for speed with pose. The speed-only improvement over the uniform reference exceeded all 200 draws of the walk-level null distribution. Source-only model selection improved the speed predictor to 0.596 without recovering an incremental benefit from pose. The additional null and sensitivity analyses did not alter this overall interpretation (Appendix~\ref{app:extra}).

\subsection{Can feature count, decision thresholds or the learner explain the deficit?}\label{sec:explain}
\begin{figure}[tb]
\centering
\includegraphics[width=\textwidth]{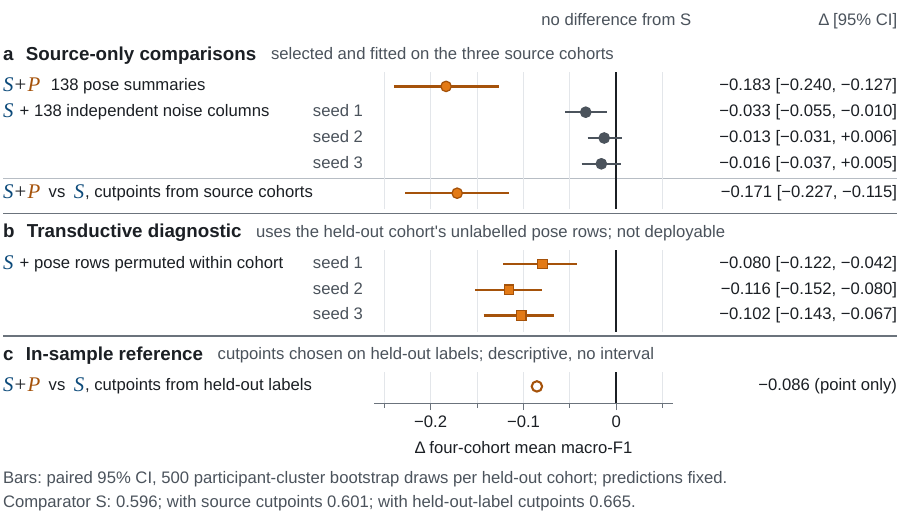}
\caption{\textbf{Simple feature-count and threshold explanations were insufficient in these diagnostic comparisons.} Points show paired differences in four-cohort mean macro-F1 from speed alone ($S$), with both arms scored by the same decision rule. (a) Source-only models: pose summaries ($S{+}P$), 138 independent noise columns (three seeds), and $S{+}P$ with cutpoints estimated on source cohorts. (b) Transductive diagnostic: each participant receives another same-cohort participant's pose rows, using the held-out cohort's unlabelled data; not a deployable model. (c) Cutpoints optimized on held-out labels: in-sample and descriptive, no interval. Bars: 95\% participant-cluster bootstrap intervals, 500 draws, predictions fixed.}
\label{fig:diag}
\end{figure}

Several explanations could account for this reduction: additional features could dilute the speed signal, decision thresholds might transfer poorly even if ranking is preserved, or the evaluated learners might fail to use predictive information in pose.
Figure~\ref{fig:diag} summarizes these comparisons by their use of held-out information; numerical results are reported in Table~\ref{tab:diag}.

Among source-only comparisons, appending 138 independent noise columns to speed degraded performance far less than appending the real pose summaries: across seeds the loss was at most 0.033 under the primary selection, and at most 0.03 within every learner family and seed.
A simple feature-count explanation is therefore insufficient.

Estimating the cutpoints of an ordinal score from source-cohort predictions increased the macro-F1 of speed alone from 0.596 to 0.601, a difference of $+0.005$ [$-0.021$, $+0.031$]. However, this adjustment did not remove the deficit of the pose-augmented predictor: $\SP-S$ was $-0.171$ [$-0.227$, $-0.115$].

Even when cutpoints were optimized on the held-out labels as a descriptive reference, the pose-augmented predictor remained below speed alone in all four cohorts. Pose also reduced ranking performance in 3DGait and BMCLab, suggesting that the transfer deficit was not solely attributable to decision thresholds (Appendix~\ref{app:diag}).

Permuting pose features between participants within each cohort reproduced approximately half of the performance deficit. The original pose features produced a further reduction of 0.068--0.104. This transductive comparison preserves cohort-level feature structure while disrupting participant correspondence and pose--speed dependence.

Small convolutional, recurrent and graph-temporal models showed a similar pattern (Table~\ref{tab:learned}). Combining the graph-temporal representation with speed reached a macro-F1 of 0.492, compared with 0.596 for speed alone. Residual correction strategies with an explicit speed-only fallback largely preserved baseline performance, whereas the evaluated ungated corrections yielded lower point estimates.

\subsection{Do advanced motion representations improve cross-cohort transfer?}\label{sec:deep}

To examine whether the deficit reflects the simplicity of the original motion summaries, we evaluated four established motion-modelling approaches under the same three-grade LOCO protocol: CTR-GCN, SkateFormer, MotionBERT and MultiROCKET. The models were evaluated both as stand-alone predictors and in combination with the walking-speed proxy.

All four stand-alone models performed below the speed-only classifier, with macro-F1 ranging from 0.252 to 0.375 against 0.596 (Table~\ref{tab:deep}(a)). Combining their predictions with speed also reduced performance, with paired differences ranging from $-0.078$ for MotionBERT to $-0.172$ for SkateFormer. All four simultaneous confidence intervals excluded zero.

The complementary clinical metrics showed a consistent pattern for these four fusion models (Table~\ref{tab:clinical}). Relative to the matched speed-only predictor, QWK decreased by 0.080--0.200, balanced accuracy decreased by 0.061--0.133, and ordinal MAE increased by 0.104--0.239 grade steps. Grade-1 sensitivity decreased by 0.161--0.332. All corresponding unadjusted 95\% participant-cluster bootstrap intervals excluded zero. Grade-0 sensitivity decreased with MotionBERT and SkateFormer, whereas no clear change was observed with CTR-GCN or MultiROCKET. Changes in grade-2 sensitivity were statistically unresolved for all four fusion models.

A bounded source-only hyperparameter search did not reverse this result (Table~\ref{tab:deep}(b)). Although tuning improved some individual models, all eight primary reference and tuned fusion comparisons remained below their corresponding speed-only predictors, with differences ranging from $-0.052$ to $-0.162$. The highest fused score among these comparisons was 0.544, obtained using fine-tuned MotionBERT with the reference fusion settings. The frozen MotionBERT variant reached 0.533 under both reference and tuned settings. Alternative probability-mixture strategies approached, but did not exceed, the speed-only reference.

The advanced biomechanical descriptors yielded a similar result. The descriptors alone reached a macro-F1 of 0.338, while combining them with speed reached 0.413, compared with 0.594 for the speed-only predictor selected from the same 12-candidate grid (paired difference $-0.182$, Bonferroni-adjusted 97.5\% CI [$-0.251$, $-0.114$]). Relative to the original speed-only reference of 0.596, the difference was $-0.183$ [$-0.252$, $-0.116$]. The corresponding speed-plus-kinematics predictor reached 0.448 under the extended candidate grid.

Together, these comparisons extend the negative result beyond handcrafted pose summaries to established graph-based, transformer-based and time-series models, as well as physically interpretable biomechanical descriptors. The result is specific to the evaluated representations, learning procedures and cross-cohort protocol.

\begin{table}[tbp]
\centering
\footnotesize
\setlength{\tabcolsep}{3.5pt}
\caption{Cross-cohort performance of established motion models and advanced biomechanical descriptors in the three-grade task. All scores are equal-cohort mean macro-F1. Panel (a) compares each representation alone and combined with speed against the original speed-only reference. Panel (b) reports reference (REF) and tuned configurations from the bounded source-only hyperparameter search, which uses fewer seeds and input streams than the initial model comparison. Differences are paired against the corresponding speed-only reference, using 50,000 participant-cluster bootstrap draws with predictions held fixed.}
\label{tab:deep}

\begin{tabular}{@{}lrrr@{}}
\multicolumn{4}{@{}l}{\textbf{(a) Advanced motion representations}}\\
\multicolumn{4}{@{}l}{Speed-only reference: \textbf{0.596}}\\[3pt]
\toprule
Representation & Alone & With speed & Paired difference [CI]\\
\midrule
CTR-GCN & 0.375 & 0.509 &
\shortstack[r]{$-0.086$\\{\scriptsize [$-0.132$, $-0.042$]}}\\[3pt]
SkateFormer & 0.252 & 0.424 &
\shortstack[r]{$-0.172$\\{\scriptsize [$-0.234$, $-0.108$]}}\\[3pt]
MotionBERT (fine-tuned) & 0.342 & 0.518 &
\shortstack[r]{$-0.078$\\{\scriptsize [$-0.130$, $-0.031$]}}\\[3pt]
MultiROCKET & 0.329 & 0.492 &
\shortstack[r]{$-0.103$\\{\scriptsize [$-0.151$, $-0.057$]}}\\[3pt]
Biomechanical descriptors ($B$) & 0.338 & 0.413 &
\shortstack[r]{$-0.183^{a}$\\{\scriptsize [$-0.252$, $-0.116$]}}\\
\bottomrule
\end{tabular}

\par\medskip

\begin{tabular}{@{}lrrrrrr@{}}
\multicolumn{7}{@{}l}{\textbf{(b) Bounded source-only hyperparameter optimization}}\\
\multicolumn{7}{@{}l}{Speed-only: REF = \textbf{0.596}; Tuned = \textbf{0.594}}\\[3pt]
\toprule
 & \multicolumn{2}{c}{Alone} &
 \multicolumn{2}{c}{With speed} &
 \multicolumn{2}{c}{Paired difference [CI]}\\
\cmidrule(lr){2-3}
\cmidrule(lr){4-5}
\cmidrule(l){6-7}
Model & REF & Tuned & REF & Tuned &
$\Delta_{\mathrm{REF}}$ & $\Delta_{\mathrm{tuned}}$\\
\midrule
CTR-GCN & 0.344 & 0.368 & 0.501 & 0.470 &
\shortstack[r]{$-0.094$\\{\scriptsize [$-0.155$, $-0.036$]}} &
\shortstack[r]{$-0.124$\\{\scriptsize [$-0.191$, $-0.059$]}}\\[3pt]
SkateFormer & 0.236 & 0.230 & 0.468 & 0.494 &
\shortstack[r]{$-0.128$\\{\scriptsize [$-0.193$, $-0.070$]}} &
\shortstack[r]{$-0.100$\\{\scriptsize [$-0.163$, $-0.043$]}}\\[3pt]
MotionBERT (FT) & 0.374 & 0.374 & 0.544 & 0.514 &
\shortstack[r]{$-0.052$\\{\scriptsize [$-0.100$, $-0.009$]}} &
\shortstack[r]{$-0.080$\\{\scriptsize [$-0.128$, $-0.040$]}}\\[3pt]
MotionBERT (Frozen) & 0.297 & 0.333 & 0.533 & 0.533 &
\shortstack[r]{$-0.062^{b}$\\{\scriptsize [$-0.097$, $-0.031$]}} &
\shortstack[r]{$-0.061^{b}$\\{\scriptsize [$-0.090$, $-0.035$]}}\\[3pt]
MultiROCKET & 0.330 & 0.397 & 0.500 & 0.432 &
\shortstack[r]{$-0.096$\\{\scriptsize [$-0.152$, $-0.038$]}} &
\shortstack[r]{$-0.162$\\{\scriptsize [$-0.223$, $-0.100$]}}\\
\bottomrule
\end{tabular}

\par\smallskip
\parbox{\textwidth}{\raggedright\scriptsize
Panel (a): Bonferroni-adjusted intervals for the eight planned motion-model contrasts (99.375\% confidence per interval).
$^{a}$Biomechanical contrast: 97.5\% confidence per interval, adjusted over two speed references. Against the matched 12-candidate speed-only reference (0.594), the paired difference is $-0.182$ [$-0.251$, $-0.114$].
Panel (b): the eight primary fusion contrasts use Bonferroni adjustment over 24 comparisons (99.792\% confidence per interval).
$^{b}$Frozen MotionBERT comparisons are outside this family and use unadjusted 95\% intervals.
FT: fine-tuned. REF denotes the reference configuration, not an entirely untuned model.
}
\end{table}

\subsection{How do pose representations behave across evaluation settings?}\label{sec:transfer}
We examined within-cohort performance and the cohort identifiability of the inputs.

\begin{figure}[tb]
\centering
\includegraphics[width=\textwidth]{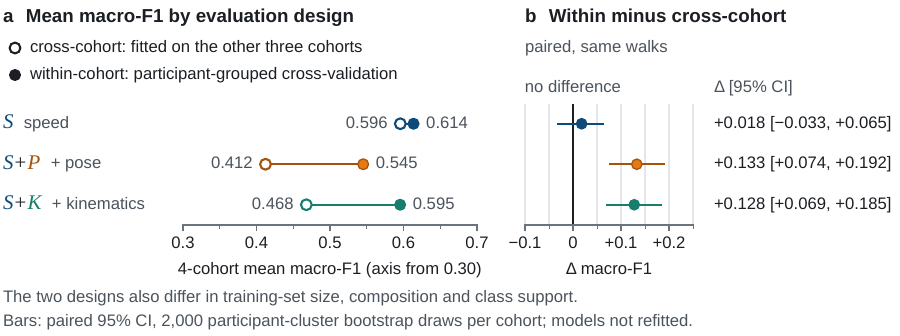}
\caption{\textbf{Within-cohort validation raised the motion-rich models much more than speed.} (a) Equal-weight four-cohort mean walk-level macro-F1 when each cohort is predicted by models fitted on the other three cohorts (open circles) or by participant-grouped cross-validation within that cohort (filled circles); points are descriptive. (b) Within-cohort minus cross-cohort difference on the same walks, with paired 95\% participant-cluster bootstrap intervals (predictions fixed, refitting excluded). The designs also differ in training-set size, composition and class support, so the difference is not an estimate of cohort shift alone.}
\label{fig:setting}
\end{figure}
First, the same feature families gave very different results when evaluated by participant-grouped within-cohort validation, a target-supervised reference, instead of transfer from other cohorts (Figure~\ref{fig:setting}; Table~\ref{tab:insite}): the within-cohort improvement was $+0.133$ for $\SP$ against $+0.018$ for $S$.
The two evaluation settings differ in training-set size, composition and class support.
Within-cohort performance also did not favour the larger representation: averaged over the four cohorts, $\SP$ remained below $S$ by $-0.068$ [$-0.121$, $-0.016$] even within cohorts.
Second, the inputs differed in how well they identified the cohort itself.
Participant-grouped cohort classification (five folds), with no severity label involved, reached a balanced accuracy of 0.938 from $P$, 0.920 from $K$ and 0.317 from $S$ (chance 0.25).
Pose summaries carry substantial cohort information, and the pose-augmented predictors show a larger performance increase than speed alone under within-cohort evaluation.

\subsection{Benchmark performance and ordinal optimization}\label{sec:benchmark}

The speed-only predictor performed competitively against published CARE-PD benchmarks (Table~\ref{tab:benchmark}). In the primary three-grade task, source-only model selection increased macro-F1 from 0.517 for fixed logistic regression to 0.596. Estimating ordinal decision thresholds on the source cohorts further increased the point estimate to 0.601, although the paired difference of 0.005 had a confidence interval spanning zero.

Under the official CARE-PD evaluation metric, which averages F1 over grades 0--2 while retaining all labelled test walks, the speed-only predictor trained on all four grades reached 0.544 (95\% CI [0.477, 0.601]). Its union and fixed-label four-grade macro-F1 scores were both 0.482, with 95\% intervals of [0.419, 0.548] and [0.413, 0.531], respectively. The corresponding balanced accuracy, QWK and ordinal MAE were 0.582, 0.580 and 0.493 grade steps (Table~\ref{tab:clinical}).

The official macro-F1 of 0.544 compares favourably with reported CARE-PD results, including STRIDE (0.4425)~\citep{mohammadi2026stride}, POTR (0.380)~\citep{adeli2025carepd}, and the concept-only BioGait classifier (0.502)~\citep{biogait2026}. These comparisons are descriptive because the published evaluation procedures differ, including BioGait's use of five subsampled sequences per retained BMCLab walk.

The negative incremental effects persisted when the three-grade predictors were evaluated on all 2,953 labelled walks under the official CARE-PD scoring convention. Across seven comparisons involving engineered-feature or MultiROCKET fusion, adding motion information reduced macro-F1 by 0.09--0.18 relative to the corresponding speed-only predictor, with all simultaneous confidence intervals excluding zero (Appendix~\ref{app:fullpopulation}, Table~\ref{tab:fullpopulation}).

For four-grade classification, we evaluated two separate source-only searches, each covering 36 candidate recipes involving ordinal regression, decision thresholds, probability calibration and alternative weighting strategies. The first search selected a rule based on three ordered thresholds applied directly to walking speed and reached a union macro-F1 of 0.53 [0.45, 0.59], compared with 0.482 for the reference predictor. The paired improvement of 0.05 had a Bonferroni-adjusted 98.3\% confidence interval of [$-0.01$, $+0.09$]. Its fixed-label macro-F1 was 0.47, indicating that the numerical improvement did not persist across scoring conventions.

The second search reached a union macro-F1 of 0.481 [0.408, 0.556] and a fixed-label macro-F1 of 0.458. Its official macro-F1 increased from 0.544 to 0.567, while ordinal MAE decreased from 0.493 to 0.469 grade steps. Neither change was statistically resolved in the paired comparisons. On the filtered evaluation subset restricted to true grades 0--2, the four-grade reference and the second ordinal search reached 0.549 and 0.577, respectively.

Expanding the candidate pool under alternative selection objectives yielded no consistent improvement over the corresponding original-pool predictors. In the three-grade task, the macro-F1 selector reached 0.57, while changes in macro-F1, QWK, MAE and balanced accuracy remained statistically unresolved. In the four-grade task, the union macro-F1 selector reached approximately 0.52, and the ordinal-error selector reduced MAE to 0.48. These numerical improvements did not establish a consistent advantage across evaluation criteria.

\begin{table}[tbp]
\centering
\footnotesize
\setlength{\tabcolsep}{4pt}
\caption{Cross-cohort performance of walking-speed predictors under different macro-F1 conventions, with published CARE-PD results for descriptive comparison. Our scores are equal-cohort means. Official, union and fixed-label scores use all 2,953 labelled walks; filtered scores use the 2,908 walks with true grades 0--2.}
\label{tab:benchmark}

\begin{tabular}{@{}lcrrrr@{}}
\toprule
Predictor & Training & Official & Union & Fixed & Filtered\\
 & grades & F1 & F1 & F1 & F1\\
\midrule

\multicolumn{6}{@{}l}{\textbf{(a) Walking-speed predictors: this study}}\\[3pt]

Fixed logistic regression & 0--2 & 0.51 & 0.44 & 0.38 & 0.517\\
Primary speed model & 0--2 & -- & -- & -- & 0.596\\
Source-estimated cutpoints & 0--2 & 0.59 & 0.51 & 0.44 & 0.601\\
Four-grade speed model & 0--3 & 0.544 & 0.482 & 0.482 & 0.549\\
Ordinal search I & 0--3 & 0.58 & 0.53 & 0.47 & --\\
Ordinal search II & 0--3 & 0.567 & 0.481 & 0.458 & 0.577\\

\bottomrule
\end{tabular}

\par\medskip

\begin{tabular}{@{}lrrr@{}}
\multicolumn{4}{@{}l}{\textbf{(b) Published leave-one-cohort-out results}}\\[3pt]
\toprule
Method & Official F1 & Reported four-grade F1 & Fixed F1\\
\midrule
CARE-PD, POTR~\citep{adeli2025carepd} & 0.380 & 0.335 & --\\
CARE-PD, MotionAGFormer~\citep{adeli2025carepd} & 0.360 & 0.3875 & --\\
STRIDE (+ gate)~\citep{mohammadi2026stride} & 0.4425 & 0.4225 & --\\
BioGait, concepts only~\citep{biogait2026} & 0.502 & -- & 0.432\\
\bottomrule
\end{tabular}

\par\smallskip
\parbox{\textwidth}{\raggedright\scriptsize
Official F1: macro-F1 over grades 0--2 present in the true labels of each cohort, retaining all labelled test walks.
Union F1: macro-F1 over the union of true and predicted grades in each cohort.
Fixed F1: macro-F1 over the fixed label set 0--3, with undefined class-specific F1 set to zero.
Filtered F1: macro-F1 over grades 0--2 on the primary three-grade evaluation population.
Models trained on grades 0--2 cannot output grade 3.
Selected results in panel (a) are reported at two decimal places or omitted to protect small clinical groups.
A dash in panel (a) indicates an unreported value rather than zero performance.
A dash in panel (b) indicates that the corresponding metric was not established from the source.
The published scores are descriptive references; exact equivalence of evaluation procedures is not assumed.
BioGait scores five subsampled sequences per retained BMCLab walk and reports averages across two seeds.
}

\end{table}

\begin{table}[tbp]
\centering
\footnotesize
\setlength{\tabcolsep}{3.5pt}
\caption{Complementary clinical performance metrics calculated from the same held-out predictions. Results are equal-cohort means, except for the grade-specific sensitivities in panel (b), which are averaged over three cohorts. Higher macro-F1, BA, QWK and sensitivity and lower MAE indicate better performance.}
\label{tab:clinical}

\begin{tabular}{@{}lrrrrrrr@{}}
\toprule
Predictor & F1 & BA & QWK & MAE &
\multicolumn{3}{c}{Sensitivity}\\
\cmidrule(l){6-8}
 & & & & & Grade 0 & Grade 1 & Grade 2\\
\midrule

\multicolumn{8}{@{}l}{\textbf{(a) Three-grade task: 2,908 walks, 107 participants}}\\[3pt]

Speed alone ($S$) & 0.596 & 0.623 & 0.540 & 0.455 & 0.724 & 0.540 & 0.606\\

Speed (fixed LR) & 0.517 & 0.569 & 0.509 & 0.543 & 0.667 & 0.348 & 0.692\\

Speed (source cutpoints) & 0.601 & 0.627 & 0.539 & 0.448 & 0.822 & 0.513 & 0.547\\

$S$ + MotionBERT (FT) & 0.518 & 0.557 & 0.441 & 0.574 & 0.681 & 0.370 & 0.620\\

$S$ + CTR-GCN & 0.509 & 0.562 & 0.460 & 0.559 & 0.702 & 0.379 & 0.606\\

$S$ + SkateFormer & 0.424 & 0.490 & 0.340 & 0.695 & 0.636 & 0.208 & 0.626\\

$S$ + MultiROCKET & 0.492 & 0.537 & 0.458 & 0.588 & 0.704 & 0.302 & 0.605\\

$\SK$ & 0.468 & 0.523 & 0.391 & 0.614 & 0.547 & 0.446 & 0.578\\

$\SP$ & 0.412 & 0.470 & 0.293 & 0.689 & 0.53 & 0.29 & 0.59\\

\midrule
\multicolumn{8}{@{}l}{\textbf{(b) Matched biomechanical comparison: 12-candidate grid}}\\[3pt]

Speed alone ($S$) & 0.594 & 0.616 & 0.548 & 0.455 & 0.690 & 0.612 & 0.677\\

$S{+}B$ & 0.413 & 0.463 & 0.312 & 0.674 & 0.491 & 0.240 & 0.703\\

$B$ alone & 0.338 & 0.406 & 0.223 & 0.737 & 0.498 & 0.112 & 0.620\\

\midrule
\multicolumn{8}{@{}l}{\textbf{(c) Four-grade task: 2,953 walks, 110 participants}}\\[3pt]

Speed alone ($S$) & 0.544 & 0.582 & 0.580 & 0.493 & 0.724 & 0.516 & 0.471\\

Ordinal search II & 0.567 & 0.585 & 0.579 & 0.469 & -- & -- & --\\

\bottomrule
\end{tabular}

\par\smallskip
\parbox{\textwidth}{\raggedright\scriptsize
F1 denotes macro-F1 over grades 0--2 on the filtered three-grade population in panels (a) and (b), and the official CARE-PD macro-F1 over grades 0--2 on all labelled walks in panel (c).
BA: balanced accuracy; QWK: quadratic weighted kappa; MAE: ordinal mean absolute error in grade steps; LR: logistic regression; FT: fine-tuned.
The established motion models in panel (a) use the training recipes of Table~\ref{tab:deep}(a).
Sensitivities in panel (b) are averaged over 3DGait, BMCLab and PD-GaM only and should be compared only within that panel.
The two-decimal sensitivities for $\SP$, the omitted sensitivities in panel (c), and the omission of grade-3 sensitivity reflect disclosure precautions for small clinical groups.
A dash indicates a result that is not reported, rather than zero performance.
}

\end{table}

\subsection{Q2: Does the conclusion depend on how the motion was processed?}\label{sec:lineage}
The primary comparisons use canonical motion representations, whose processing may affect estimates of transfer.
Because these files are one processed product of the original recordings, a representation comparison could fail for reasons of processing rather than transfer.
We compared the available motion products record by record without model fitting (Table~\ref{tab:lineage}) and repeated the primary prediction comparison using speed derived from the original trajectories. The PD-GaM original-file comparison was restricted to versions 3.0--4.0 because the earlier file was unavailable.

The labels pass through canonicalization unchanged: each of the 2,953 labelled canonical records carries the same grade and the same medication and auxiliary fields as the original record to which it joins one-to-one (3DGait 90, BMCLab 781, PD-GaM 1,701, T-SDU-PD 381; grade-3 walks included).
Body pose also agrees frame by frame, but the canonical root path is a close, non-rigid re-expression of the original one, produced by a step we could not identify.
The legacy encoder inputs copy the original path exactly up to scale for BMCLab but do not follow it for 3DGait and T-SDU-PD, whose original files are the same stored files in releases 1.0--4.0; this is a difference between derived products, not a change of recording.

The canonical speed could therefore still carry a processing artifact, so a post hoc analysis reran the source-selected comparison with the single speed column computed by the same formula from the original trajectory ($S_{\mathrm{orig}}$, $S_{\mathrm{orig}}{+}P$), holding walks, folds, candidates, the 138 canonical pose columns and the 2,000 bootstrap draws fixed.
This matched-column substitution assesses sensitivity specifically to the source of speed while retaining canonical pose.
The sensitivity estimand is
\begin{equation}
\Delta\Delta=[M(S_{\mathrm{orig}}{+}P)-M(S_{\mathrm{orig}})]-[M(\SP)-M(S)].
\end{equation}
Before evaluating the original-speed models, we specified that sensitivity to speed source would be considered small if the $\Delta\Delta$ interval fell within $\pm0.05$ and the original-speed contrast interval remained below zero.
The margin is study-specific and does not establish clinical equivalence; the associated consistency and input checks are described in Appendix~\ref{app:lineage}.
Original and canonical speed ranked walks almost identically (Spearman correlation at least 0.9994 in every cohort; median ratio 1.000--1.002, but 0.973 in T-SDU-PD).
With original-trajectory speed, speed alone reached 0.578 and pose plus speed 0.404, a contrast of $-0.175$ [$-0.234$, $-0.116$] instead of $-0.183$; $\Delta\Delta$ was $+0.009$ [$-0.019$, $+0.039$], within the prespecified $\pm0.05$ ($+0.006$ [$-0.020$, $+0.036$] with candidates locked to the canonical selections; Appendix Table~\ref{tab:rootspeed}).
The four-cohort mean contrast was stable under speed-source substitution, while cohort-specific contrasts varied: in BMCLab $\Delta\Delta$ was $+0.055$ [0.018, 0.096], mostly because the speed-only arm changed by $-0.046$ [$-0.085$, $-0.010$] despite near-identical ranks.

\subsection{Does a frozen pretrained encoder on another product change the picture?}\label{sec:probe}
An exploratory probe applied the frozen MoMask encoder~\citep{guo2024momask}, from the checkpoint distributed with the CARE-PD code~\citep{carepd2025code}, to the release-1.3 encoder inputs, the product it was designed for.
Its comparator $S_{\mathrm{in}}$ applies the speed formula to the same input files; both arms use the six candidates and source-only selection on the 2,906 eligible walks present in those files.
The encoder analysis differs from the published benchmark protocol. Following a label-independent comparability check, its speed comparator was changed from canonical $S$ to $S_{\mathrm{in}}$ before accessing evaluation labels (Appendix~\ref{app:c3x}).
The representation used to derive speed affected cross-cohort performance: input-derived speed scored 0.404 against 0.590 for canonical speed, with most of the difference arising in 3DGait (0.099 against 0.677), where legacy input trajectories differ from the original trajectories.
On these 2,906 walks the frozen MoMask representation reached $M$ of 0.288 [0.243, 0.321], below the uniform reference of 0.322, against 0.404 [0.356, 0.435] for speed from the same inputs (paired difference $-0.117$ [$-0.152$, $-0.077$]); every encoder candidate scored below every input-speed candidate, and the threshold-free between-participant concordance was also lower ($-0.060$ [$-0.105$, $-0.022$]).
This matched-input comparison characterizes the transfer performance of the frozen MoMask encoder under the study-specific protocol (Appendix~\ref{app:c3x}).

\subsection{Q3: What does a walk-level score measure when grades are assigned at other units?}\label{sec:occasion}
The clinical rating occasion defines the unit at which the underlying grade was assigned.
BMCLab is the one cohort in which the existing predictions can be re-scored at the level of the rating occasion (Section~\ref{sec:target}).
Reweighting its 42 participant-by-medication-state cells instead of walks changed the BMCLab macro-F1 of $S$, $\SP$ and $\SK$ by at most 0.021.
Pooling probabilities within each cell changed results more and widened uncertainty (participant bootstrap, 1,000 draws): the $\SP-S$ contrast was $-0.158$ under walk-level scoring and $-0.117$ [$-0.290$, $+0.076$] under cell-level mean-probability pooling, an interval that includes zero.
Walk-level and rating-occasion-level scoring weight repeated observations differently and yield different performance estimates and uncertainty.
Equivalent occasion-level analyses are not possible for the other cohorts because the necessary recording and rating keys are not released (Figure~\ref{fig:rated}).
Record-level agreement of released and original grades establishes annotation preservation (Section~\ref{sec:lineage}), while the rating-provenance analysis identifies cohort-specific rated objects and occasions, including an unresolved instrument in BMCLab (Section~\ref{sec:target}). Clinical comparability therefore requires a separate assessment of the grading procedures.

\section{Discussion}\label{sec:discussion}

Walking speed provided a strong reference across the evaluated clinical cohorts. Neither handcrafted motion summaries nor established motion models and advanced biomechanical descriptors improved mean cross-cohort macro-F1 when combined with matched speed-only predictors. The complementary clinical metrics revealed that the performance reduction extended beyond macro-F1 to balanced accuracy, ordinal agreement and prediction error, with a particularly consistent reduction in grade-1 sensitivity among the established motion-model fusions. Hyperparameter optimization and alternative ordinal decision strategies further demonstrated the value of evaluating additional model complexity against a well-optimized clinical baseline.

The diagnostic comparisons provide further insight into the relationship between representation complexity and cross-cohort generalization. Input dimensionality and decision thresholds alone could not explain the observed performance reduction. Pose and kinematic features identified their originating cohorts substantially more accurately than speed, while predictors incorporating these features showed larger performance gains under within-cohort evaluation. These findings suggest that richer representations capture substantial cohort-associated information alongside potentially relevant clinical information. Learning strategies that distinguish transferable clinical information from cohort-associated variation may therefore be particularly valuable. The residual correction experiments also suggest that a speed-only fallback can help preserve performance when complementary information is unreliable.

The provenance of movement representations provides another important perspective on cross-cohort performance. The original-trajectory sensitivity analysis preserved the primary contrast, while the comparison of legacy encoder inputs revealed substantial cohort-specific differences in speed-derived performance. The matched-input MoMask evaluation further illustrates the importance of deriving competing representations from comparable movement products. Upstream processing is consequently part of the experimental input definition rather than simply a technical preprocessing detail.

These findings should also be interpreted in relation to the underlying clinical assessments. Both clinical gait rubrics considered in this study explicitly refer to walking speed, which may partly explain its predictive strength. However, the released grades also reflect differences in assessment procedures and rated objects. In BMCLab, aggregating predictions at the 42 clinical rating cells rather than the 781 individual walks changed the estimated incremental effect and widened its uncertainty. This distinction is important for interpreting prediction performance in datasets containing repeated recordings.

Together, these findings connect representation learning with clinical measurement. Cross-cohort gait-grading models should be evaluated against strong clinical baselines, using documented movement representations and evaluation units aligned with the underlying clinical assessments.

\section{Limitations}\label{sec:limits}

The clinical grades in CARE-PD were assigned under different assessment procedures, and rating-occasion identifiers were available for only one cohort. This restricted the evaluation at the clinical rating level to BMCLab. The relatively small number of grade-3 samples also limited the assessment of performance at the highest severity level. Differences in clinical populations, acquisition systems and grading procedures could not be disentangled when examining cross-cohort performance variation.

Walking speed was derived from the released root trajectories rather than independently calibrated physical measurements. The original-trajectory analysis supported the robustness of the primary finding. The observed lack of incremental benefit from motion representations applies to the evaluated feature sets, architectures and learning strategies.

The present study focuses on cross-cohort prediction of released gait grades and the clinical interpretation of these predictions. Future clinical studies could build on these findings by examining how automated gait grading informs clinical assessments, longitudinal patient monitoring and treatment decisions.

\section{Conclusion}

This study establishes walking speed as a strong empirical reference for cross-cohort clinical gait grading. Using only a single predictive feature, the four-grade speed model achieved an official CARE-PD macro-F1 of 0.544, exceeding the reported scores of STRIDE (0.4425) and the concept-only BioGait classifier (0.502) in descriptive benchmark comparisons. Under matched three-grade evaluation, walking speed alone achieved a macro-F1 of 0.596, compared with 0.412 when combined with pose summaries (paired difference $-0.183$, 95\% CI [$-0.240$, $-0.127$]). Complementary clinical metrics reinforced this finding, with quadratic weighted kappa of 0.540 versus 0.293 and ordinal mean absolute error of 0.455 versus 0.689 grade steps. The same overall pattern was observed across the evaluated advanced motion models, biomechanical descriptors and hyperparameter searches.

The movement-product analysis demonstrated the robustness of the primary finding, with the paired difference remaining at $-0.175$ (95\% CI [$-0.234$, $-0.116$]) when speed was derived from the original trajectories. The clinical-provenance analysis confirmed the preservation of all 2,953 grade annotations and established that 781 walks in BMCLab corresponded to 42 clinical rating cells, highlighting the importance of aligning predictive evaluation with the underlying clinical measurement unit.

Together, these findings reveal that richer representations do not necessarily provide more transferable predictive information. They highlight three principles for motion-based healthcare machine learning: evaluate representation complexity against strong clinical baselines, account for the provenance of movement data, and align predictive evaluation with clinically meaningful measurement units.

\paragraph{Data and ethics.}
This study used previously released, anonymized SMPL data and involved no new participant recruitment or re-identification. CARE-PD reports the underlying ethical approvals and anonymization procedures~\citep{adeli2025carepd}. The analyzed dataset corresponds to the \texttt{vida-adl/\allowbreak CARE-PD} Hugging Face revision \texttt{d53fe92}~\citep{carepd2026card}; file integrity was checked against the archived dataset record (\url{https://doi.org/10.5683/SP3/TWIKMK}). Original motion files, canonical representations, and legacy encoder inputs were accessed for the analyses described above. Dataset documentation gives differing license statements (CC BY-NC 4.0 in the text and CC BY-NC-ND 4.0 in the metadata); no underlying data or individual-walk records are redistributed.

\paragraph{Code availability.}
Analysis code and execution instructions for the matched cross-cohort comparisons, motion models, biomechanical descriptors, benchmark evaluation, ordinal optimization and provenance analyses are available at \url{https://github.com/AliAmini93/care-pd-gait-speed-controls}. The original code is released under the MIT licence, with third-party components subject to their respective licences. External model dependencies and pretrained weights are specified in the repository documentation.

\paragraph{AI usage statement.}
AI tools were used to assist with code development, computational analyses, and manuscript preparation. The authors take responsibility for the reported analyses, code and manuscript content.

\bibliographystyle{plainnat}
{\emergencystretch=1.5em
\bibliography{references}}

\clearpage
\appendix
\titleformat{\section}{\large\bfseries}{Appendix \thesection.}{0.55em}{}
\renewcommand{\thetable}{\Alph{section}\arabic{table}}
\renewcommand{\theHtable}{\Alph{section}.\arabic{table}}
\section{Specifications and supplementary results for Q1}\label{app:results}
\setcounter{table}{0}
This appendix provides additional methodological specifications and results for Q1. Clinical rating provenance and movement-product analyses are presented in Appendices~\ref{app:provenance} and~\ref{app:lineage}, respectively.

\subsection{Analysis specifications}\label{app:specs}

\emph{Source-only} analyses restrict model selection and fitting to the three source cohorts. Any additional information used for input preparation is specified separately.
\emph{Transductive} analyses also use the held-out cohort's unlabelled features and are diagnostic, not deployable.
\emph{Label-optimized in-sample} analyses choose parameters on the held-out labels themselves; they provide descriptive in-sample references, not deployable performance estimates or guaranteed upper bounds.
\emph{Target-supervised within-cohort} analyses fit and select on labelled participants of the evaluated cohort; they are a within-cohort reference, neither a source-only transfer estimate nor a transductive diagnostic.
\emph{Data-provenance} analyses characterize relationships among released motion files without fitting or evaluating a prediction model.

To test whether a high-dimensional input alone explains the pose result, we append 138 independent standard-normal columns to speed (source-only).
We separately break the participant--pose correspondence within each cohort, keeping cohort-level feature structure: each participant's walks receive the pose rows of a different participant of the same cohort.
On the held-out cohort this uses that cohort's unlabelled pose rows, so the permuted arm is transductive.
For ordinal predictions we separate ranking from classification thresholds: thresholds estimated from source-cohort predictions are source-only, whereas thresholds optimized on held-out labels are label-optimized in-sample.

We compare cross-cohort evaluation with participant-grouped within-cohort validation, using the same six candidates selected by nested participant-grouped cross-validation inside each cohort (5 outer and 3 inner folds).

We compare speed with small one-dimensional convolutional and recurrent sequence models and with a rotation-based graph-temporal encoder.
For the graph model, we also evaluate a stacking pipeline that combines speed with the encoder's out-of-source predictions; three independent noise columns appended to speed provide a matched small-dimension control.

An exploratory study tested whether movement residuals, conditioned on speed, can improve the speed classifier.
The candidates used joint-rotation features, phase-aligned cyclic summaries, environmental agreement, or participant-level shrinkage, each with a matched ungated or unshrunk control.
The environmental-agreement variant was excluded from predictive comparisons because its eligibility criterion required access to held-out-cohort grades.
Participant-level shrinkage was tuned with a validation procedure that was not fully nested; its developmental performance is therefore not interpreted as an unbiased participant-held-out estimate.

Joint trajectories were resampled to 30 Hz and divided into 64-frame windows with a stride of 32 frames. CTR-GCN and SkateFormer used joint and bone sequences and their temporal differences, while MotionBERT used projected 17-joint sequences. The reference neural models were trained for 60 epochs using three random seeds, with model selection based on inner leave-one-source-cohort-out validation. MultiROCKET features were aggregated across windows and classified using ridge regression. For fusion, out-of-fold motion predictions were combined with walking speed.

The bounded hyperparameter search considered up to six candidate configurations per motion-model family. Neural configurations were evaluated through successive screening and confirmation on the source cohorts. Biomechanical descriptors were computed over complete walks, and predictors based on speed, biomechanical descriptors and their combination were selected from an identical grid of 12 candidate learners. The same selection procedure was used for the speed-plus-kinematics comparison.

The two four-grade ordinal searches each evaluated 36 candidate recipes covering ordinal regression, ordered thresholds, probability calibration and alternative weighting strategies. The multi-objective search considered 37 recipes for the three-grade task and 38 for the four-grade task, using six selection objectives. For each objective, the extended candidate pool was compared with the original six-candidate pool under the same nested source-cohort selection procedure. Performance was evaluated using 50,000 shared participant-cluster bootstrap draws.

\subsection{Additional analyses of the primary comparison}\label{app:extra}
Table~\ref{tab:site} gives the per-cohort values behind Figure~\ref{fig:cohort}a, together with the fixed-logistic speed arm.

\begin{table}[h]
\centering\footnotesize\setlength{\tabcolsep}{2.6pt}
\caption{Per-cohort macro-F1 and paired differences [95\% participant-cluster bootstrap CI, 2,000 draws]. $\SLR$: fixed logistic regression (point value). $S$, $\SP$: source-selected. Participant and walk counts are in Table~\ref{tab:cohorts}.}
\label{tab:site}
\begin{tabular}{@{}llllll@{}}
\toprule
Cohort & $\SLR$ & $S$ & $\SP$ & $\SP-S$ & $S-\SLR$\\
\midrule
3DGait & 0.539 & 0.677 [0.542, 0.796] & 0.281 [0.180, 0.375] & $-0.396$ [$-0.516$, $-0.278$] & $+0.138$ [0.065, 0.222]\\
BMCLab & 0.433 & 0.633 [0.482, 0.743] & 0.475 [0.345, 0.584] & $-0.158$ [$-0.279$, $-0.029$] & $+0.200$ [0.099, 0.297]\\
PD-GaM & 0.647 & 0.642 [0.570, 0.693] & 0.462 [0.377, 0.532] & $-0.180$ [$-0.252$, $-0.115$] & $-0.004$ [$-0.052$, 0.039]\\
T-SDU-PD & 0.449 & 0.431 [0.239, 0.607] & 0.431 [0.314, 0.528] & $+0.000$ [$-0.131$, 0.128] & $-0.018$ [$-0.063$, 0.033]\\
\bottomrule
\end{tabular}
\end{table}

Participant weighting did not change the conclusion; on the same participant draws, three distinct estimands gave: with participant-weighted training (equal total weight per participant before class balancing, candidates reselected), $\SP-S$ was $-0.177$ [$-0.222$, $-0.131$] under walk-level evaluation and $-0.175$ [$-0.216$, $-0.130$] when evaluation also weights each participant equally within its cohort; with walk-weighted training and participant-weighted evaluation it was $-0.197$ [$-0.246$, $-0.144$].
The direction held within each learner family and with $K$ in place of $P$.
Within speed terciles of each held-out cohort, $\SP-S$ was $-0.097$ [$-0.154$, $-0.032$] (slow), $-0.061$ [$-0.124$, $0.002$] (middle) and $-0.028$ [$-0.095$, $0.032$] (fast), so no four-cohort stratum mean showed a gain; cohort-level estimates varied and were unadjusted (T-SDU-PD fast $+0.130$ [$-0.006$, $0.242$]; PD-GaM fast $+0.074$ [0.000, 0.222]).

Per cohort, the fixed-logistic $S-\FU$ interval excluded 0 only for 3DGait and PD-GaM.
Under source selection the T-SDU-PD interval still includes 0, at $+0.102$ [$-0.059$, $0.281$].
$S$ beat all 100 draws of the participant-preserving null, as did $\SP$; both comparisons are descriptive.
Across five additional refit seeds, performance ranged from 0.588 to 0.592, compared with 0.596 for the selected seed.
Duration alone was far weaker on the mean (Table~\ref{tab:main}) but not clearly on T-SDU-PD ($D-S=-0.029$ [$-0.227$, $0.150$]).
Adding duration to speed lowered the source-selected mean ($\SD-S=-0.070$ [$-0.106$, $-0.028$]), though not on BMCLab ($+0.011$) or T-SDU-PD ($+0.006$); under the fixed logistic model it rose ($\SD$ 0.526 against 0.517).
The sensitivity speed arm did worse ($\Salt-S=-0.053$ [$-0.083$, $-0.027$]).

$S-\SLR=+0.079$ [0.042, 0.115] is matched on identical walks.
It is exploratory, motivated by the fixed-logistic result, and uneven across cohorts (Table~\ref{tab:site}), shrinking to $+0.038$ [0.004, 0.075] without BMCLab.

A descriptive null of the fixed-logistic analysis permuted training-cohort walk labels (200 draws), ignoring participant clusters.
The analysis protocol also specified a participant-preserving null comparison, with a rank-based threshold of 0.05 over 100 draws required to support a positive claim: participants were assigned permuted donors within each cohort, training labels were sampled from donor walks with replacement, held-out labels remained unchanged, and selected models were refitted without reselection.
The participant-preserving null of the source-selected analysis removes the speed signal too, so it screens out spurious gains rather than estimating a pose-only penalty: its $\SP-S$ had mean $-0.049$ and central 95\% interval [$-0.161$, $+0.049$], and the observed rank value was 0.990.
The fixed-logistic analysis's walk-label null had the opposite sign to the participant-preserving null (mean $\SP-S$ of $+0.056$, with 54\% of draws at or above the 0.05 margin).
A prespecified secondary contrast, $\SP$ minus fixed-logistic $S$, could only qualify a positive result; the latter was $-0.105$ [$-0.156$, $-0.054$].
An exploratory rank analysis given $S$, $\Salt$ and $D$ was inconclusive: $\SP-S=-0.040$ [$-0.167$, $0.071$] and $\SK-S=-0.108$ [$-0.229$, $0.011$]; on synthetic speed-only data it still attributed about $+0.04$ to $\SP-S$.

Among 46 participants with at least three walks and two distinct grades, faster walks had lower grades for 45 (mean Spearman $\rho=-0.543$ [$-0.617$, $-0.459$]).
Of these, 29 are from PD-GaM and none from 3DGait; medication state or session may affect both speed and grade.
Averaging posteriors within each held-out participant lowered both arms ($S$ 0.488, $\SP$ 0.331; this uses held-out participant grouping).

Within-cohort scaling (the transductive arms of Table~\ref{tab:main}) closed the deficit without a statistically resolved mean gain, $S_z{+}P_z-S_z=+0.018$ [$-0.036$, $0.071$], partly because $S_z$ itself fell below $S$ ($-0.058$ [$-0.111$, $-0.003$]).
The interval of the within-cohort-scaled contrast $S_z{+}P_z-S_z$ excluded zero only on PD-GaM ($+0.088$ [0.016, 0.166], unadjusted).

\subsection{Diagnostic controls}\label{app:diag}
Table~\ref{tab:diag} gives the values drawn in Figure~\ref{fig:diag}, with the absolute $M$ of each arm.
Its pose row re-scores the primary predictions with the diagnostics' own 500 draws, so it shares the primary point estimate but not its interval ($[-0.2397, -0.1267]$ against $[-0.2395, -0.1270]$ with 2,000 draws).

\begin{table}[h]
\centering\footnotesize\setlength{\tabcolsep}{5pt}
\caption{Diagnostic controls for the pose deficit (source-selected, four-cohort mean $M$). Differences are paired against $S$ [95\% participant-cluster bootstrap CI, 500 draws, predictions fixed]; the $\SP$ row therefore has a slightly different interval from the 2,000-draw primary analysis. Noise and permutation rows list three seeds; the permutation rows are transductive. The oracle rows use held-out labels and provide descriptive in-sample references, not estimates of deployable performance.}
\label{tab:diag}
\begin{tabular}{@{}>{\raggedright\arraybackslash}p{0.47\textwidth}ll@{}}
\toprule
Condition & $M$ & Difference from $S$\\
\midrule
$S$ (argmax) & 0.596 [0.524, 0.647] & ---\\
$\SP$ (argmax) & 0.412 [0.350, 0.455] & $-0.183$ [$-0.240$, $-0.127$]\\
$S$ + 138 independent noise columns, seed 1 & 0.563 [0.494, 0.616] & $-0.033$ [$-0.055$, $-0.010$]\\
\quad seed 2 & 0.583 [0.512, 0.634] & $-0.013$ [$-0.031$, 0.006]\\
\quad seed 3 & 0.580 [0.510, 0.633] & $-0.016$ [$-0.037$, 0.005]\\
$S$ + pose rows permuted within cohort, seed 1 & 0.516 [0.435, 0.576] & $-0.080$ [$-0.122$, $-0.042$]\\
\quad seed 2 & 0.480 [0.404, 0.535] & $-0.116$ [$-0.152$, $-0.080$]\\
\quad seed 3 & 0.493 [0.424, 0.553] & $-0.102$ [$-0.143$, $-0.067$]\\
Source-estimated cutpoints, $S$ & 0.601 [0.529, 0.655] & ---\\
Source-estimated cutpoints, $\SP$ & 0.429 [0.372, 0.472] & $-0.171$ [$-0.227$, $-0.115$]\\
Held-out-label oracle cutpoints, $S$ & 0.665 & ---\\
Held-out-label oracle cutpoints, $\SP$ & 0.579 & $-0.086$ (point)\\
\bottomrule
\end{tabular}
\end{table}

On two cohorts the pose-enhanced model also ranked walks worse: the Spearman correlation between expected and reported grade fell from 0.738 to 0.599 on 3DGait and from 0.688 to 0.400 on BMCLab, whereas changes were small on PD-GaM (0.539 against 0.507) and T-SDU-PD (0.433 against 0.404).
On PD-GaM and T-SDU-PD the loss comes mostly from decision thresholds that were learned on the source cohorts and misplaced in the held-out cohort; for example, $\SP$ predicted grade 0 for 1,430 of 1,666 PD-GaM walks.
On 3DGait, $\SP$ predicted grade 2 for 67 of 80 walks; source-estimated cutpoints raised its 3DGait macro-F1 from 0.281 to 0.540, but ranking also deteriorated there.

\subsection{Evaluation setting}\label{app:insite}
Table~\ref{tab:insite} gives the values drawn in Figure~\ref{fig:setting}, with marginal intervals and the within-cohort contrasts against $S$.

\begin{table}[h]
\centering\footnotesize\setlength{\tabcolsep}{5pt}
\caption{Cross-cohort (LOCO, source-selected) versus participant-grouped within-cohort macro-F1 $M$ [95\% participant-cluster bootstrap CI, 2,000 draws]. Within-cohort models use the same six candidates trained and selected on each cohort's own participants. The two designs differ in training-set size and composition.}
\label{tab:insite}
\begin{tabular}{@{}llll@{}}
\toprule
Input & Cross-cohort & Within-cohort & Within minus cross\\
\midrule
$S$ & 0.596 [0.521, 0.652] & 0.614 [0.552, 0.654] & $+0.018$ [$-0.033$, $+0.065$]\\
$\SP$ & 0.412 [0.353, 0.453] & 0.545 [0.480, 0.596] & $+0.133$ [$+0.074$, $+0.192$]\\
$\SK$ & 0.468 [0.394, 0.522] & 0.595 [0.528, 0.642] & $+0.128$ [$+0.069$, $+0.185$]\\
\midrule
\multicolumn{2}{@{}l}{Within-cohort $\SP-S$} & $-0.068$ [$-0.121$, $-0.016$] & \\
\multicolumn{2}{@{}l}{Within-cohort $\SK-S$} & $-0.018$ [$-0.067$, $+0.028$] & \\
\bottomrule
\end{tabular}
\end{table}

\subsection{Learned temporal models and residual corrections}\label{app:learned}
Table~\ref{tab:learned} gives the values summarized in Section~\ref{sec:explain}.

\begin{table}[h]
\centering\footnotesize\setlength{\tabcolsep}{4pt}
\caption{Learned temporal models and exploratory residual corrections, four-cohort mean macro-F1 $M$ and paired difference from source-selected $S$ (0.596) [95\% participant-cluster bootstrap CI, 2,000 draws]. Sequence models: two seeds each, selected from three configurations; the graph encoder used one configuration. The frozen-pretrained-encoder probe is reported separately using another walk set and comparator (Table~\ref{tab:c3x}). Residual corrections are differences only.}
\label{tab:learned}
\begin{tabular}{@{}>{\raggedright\arraybackslash}p{0.47\textwidth}ll@{}}
\toprule
Pipeline & $M$ & Difference from $S$\\
\midrule
1D CNN/GRU, pose sequence only, seed 1 & 0.296 [0.246, 0.338] & $-0.300$ [$-0.376$, $-0.222$]\\
\quad seed 2 & 0.304 [0.259, 0.337] & $-0.292$ [$-0.364$, $-0.218$]\\
1D CNN/GRU, pose and root velocity, seed 1 & 0.387 [0.335, 0.428] & $-0.208$ [$-0.277$, $-0.138$]\\
\quad seed 2 & 0.410 [0.357, 0.449] & $-0.185$ [$-0.244$, $-0.128$]\\
Graph-temporal encoder $N$ (24 joint rotations) & 0.285 [0.236, 0.324] & \\
$S$ stacked with $N$ & 0.492 [0.412, 0.553] & $-0.104$ [$-0.141$, $-0.068$]\\
$S$ + 3 independent noise columns & 0.589 [0.513, 0.645] & $-0.007$ [$-0.023$, $+0.007$]\\
\midrule
Joint-rotation residual, source-gated & & 0.000 (gate closed in all folds)\\
\quad same residual without gate & & $-0.136$ [$-0.189$, $-0.082$]\\
Cyclic-shape residual, source-gated & & $-0.002$ [$-0.023$, $+0.023$]\\
\quad same residual without gate & & $-0.041$ [$-0.081$, $-0.001$]\\
\quad variance-penalized residual & & $-0.078$ [$-0.122$, $-0.033$]\\
Cyclic residual with participant-level shrinkage & & $-0.0005$ [$-0.019$, $+0.019$]\\
\quad same residual, unshrunk & & $-0.018$ [$-0.058$, $+0.020$]\\
Environmental-agreement residual & \multicolumn{2}{l}{not scored (eligibility rule used held-out grades)}\\
\bottomrule
\end{tabular}
\end{table}

\subsection{Full-population benchmark evaluation}\label{app:fullpopulation}

Table~\ref{tab:fullpopulation} reports the incremental performance of the selected motion representations when the three-grade predictors are evaluated on all labelled walks under the official CARE-PD scoring convention.

\begin{table}[!ht]
\centering
\footnotesize
\setlength{\tabcolsep}{5pt}
\caption{Incremental performance of motion representations on all 2,953 labelled walks. Differences are relative to the corresponding speed-only predictor under the official CARE-PD macro-F1 convention. All predictors were trained on grades 0--2. Simultaneous 95\% confidence intervals for the family of seven comparisons were obtained using Bonferroni adjustment and 50,000 shared participant-cluster bootstrap draws.}
\label{tab:fullpopulation}
\begin{tabular}{@{}lcc@{}}
\toprule
Predictor & Speed reference & Paired difference [CI]\\
\midrule
$\SK$ & Six candidates & $-0.12$ [$-0.18$, $-0.06$]\\
$\SP$ & Six candidates & $-0.18$ [$-0.25$, $-0.10$]\\
$\SK$ & Twelve candidates & $-0.14$ [$-0.20$, $-0.08$]\\
$S{+}B$ & Twelve candidates & $-0.18$ [$-0.26$, $-0.10$]\\
$S$ + MultiROCKET (initial) & Six candidates & $-0.10$ [$-0.14$, $-0.05$]\\
$S$ + MultiROCKET (REF) & Six candidates & $-0.09$ [$-0.14$, $-0.04$]\\
$S$ + MultiROCKET (Tuned) & Twelve candidates & $-0.16$ [$-0.21$, $-0.11$]\\
\bottomrule
\end{tabular}
\end{table}

\subsection{Analysis registry}\label{app:registry}

Table~\ref{tab:registry} summarizes the analytical sequence and evaluation protocols.

\begin{table}[htbp]
\centering
\footnotesize
\setlength{\tabcolsep}{3pt}
\caption{Overview of analysis specification, evaluation protocols and participant-cluster bootstrap draws. The initial hypotheses preceded model evaluation; subsequent comparisons were developed in response to earlier findings. No study-wide protocol was publicly preregistered.}
\label{tab:registry}

\begin{tabular}{@{}>{\raggedright\arraybackslash}p{0.36\textwidth}>{\raggedright\arraybackslash}p{0.27\textwidth}>{\raggedright\arraybackslash}p{0.24\textwidth}r@{}}
\toprule
Analysis & Specification & Evaluation protocol & Draws\\
\midrule

Fixed-logistic H1/H2 (Table~\ref{tab:main}) & Before initial evaluation & Source-only & 2,000\\

Primary matched comparison (Tables~\ref{tab:main} and~\ref{tab:site}) & After fixed-logistic results; criteria fixed before scoring & Source-only & 2,000\\

Secondary comparisons (Appendix~\ref{app:extra}) & With the primary analysis & Source-only or transductive & 2,000\\

Diagnostic controls (Table~\ref{tab:diag}) & Exploratory & Source-only, transductive or label-optimized & 500\\

Within-cohort validation (Table~\ref{tab:insite}) & Exploratory & Participant-grouped within-cohort & 2,000\\

Learned temporal models and residual corrections (Table~\ref{tab:learned}) & Exploratory & Source-only & 2,000\\

BMCLab rating-cell evaluation (Section~\ref{sec:occasion}) & Exploratory & Rating-level re-scoring & 1,000\\

Frozen MoMask probe (Table~\ref{tab:c3x}) & Matched-input exploratory comparison & Source-only fitting & 2,000\\

Movement and clinical-label provenance (Appendices~\ref{app:provenance} and~\ref{app:lineage}) & Descriptive & Record-level and documentation analysis & ---\\

Speed-source sensitivity (Table~\ref{tab:rootspeed}) & Post hoc; criterion fixed before scoring & Source-only & 2,000\\

Established motion models and hyperparameter optimization (Table~\ref{tab:deep}) & Extended comparison & Source-only & 50,000\\

Advanced biomechanical descriptors (Tables~\ref{tab:deep} and~\ref{tab:clinical}) & Extended matched comparison & Source-only fitting & 50,000\\

Benchmark and ordinal optimization (Section~\ref{sec:benchmark}) & Extended comparison & Source-only & 50,000\\

Full-population benchmark evaluation (Table~\ref{tab:fullpopulation}) & Post hoc sensitivity analysis & Source-only fitting & 50,000\\

\bottomrule
\end{tabular}

\par\smallskip
\parbox{\textwidth}{\raggedright\scriptsize
Protocol-specific input preparation is described in Appendix~\ref{app:specs}.
Draw counts refer to the principal comparisons within each analysis.
The analyses reuse the same four cohorts.
}
\end{table}

\clearpage
\section{Rating provenance by cohort}\label{app:provenance}
\setcounter{table}{0}
\begin{table}[!h]
\centering\footnotesize\setlength{\tabcolsep}{3pt}
\caption{Rating provenance by cohort, from the source publications and public CARE-PD loader code.}
\label{tab:provenance}
\begin{tabular}{@{}l>{\raggedright\arraybackslash}p{0.18\textwidth}>{\raggedright\arraybackslash}p{0.25\textwidth}>{\raggedright\arraybackslash}p{0.23\textwidth}>{\raggedright\arraybackslash}p{0.19\textwidth}@{}}
\toprule
Cohort & Rater & Rated object and occasion & Released key; propagation in legacy loaders & Instrument\\
\midrule
3DGait & undocumented & a video recorded during an MDS-UPDRS gait examination on an instrumented walkway; examination occasion undocumented~\citep{wang2023video} & no occasion key; one score per source-video name & MDS-UPDRS, named by the source~\citep{wang2023video}\\
\addlinespace[3pt]
BMCLab & two movement-disorder physiotherapists, by consensus~\citep{shida2023public} & a live UPDRS examination at the start of each ON or OFF medication session; walking trials recorded afterwards~\citep{shida2023public} & participant $\times$ medication state; 42 cells (19 participants with both states, 4 with one), 8--22 walks each; the session score is copied to every trial of that state & unresolved: the source cites the 1987 UPDRS with mixed item numbering~\citep{shida2023public}; CARE-PD names the MDS-UPDRS~\citep{adeli2025carepd}\\
\addlinespace[3pt]
PD-GaM & trained clinicians~\citep{dadashzadeh2024pecop} & a whole gait-task video, turns included~\citep{adeli2026gaitgen}; visits at 8-week intervals~\citep{dadashzadeh2024pecop} & video key not released; a video's score is copied to every segment sharing its base name & UPDRS written, MDS-UPDRS cited~\citep{dadashzadeh2024pecop}\\
\addlinespace[3pt]
T-SDU-PD & one expert annotator~\citep{sabo2020assessment}; CARE-PD writes ``expert clinicians''~\citep{adeli2025carepd} & one walking bout per recording day, randomly chosen when several were recorded, scored from Kinect video, over several weeks~\citep{sabo2020assessment,sabo2022estimating} & day and file keys not released; sub-clips and passes cut from one annotated file share its score & UPDRS gait criterion, MDS-UPDRS cited~\citep{sabo2020assessment}\\
\bottomrule
\end{tabular}
\end{table}
Table~\ref{tab:provenance} expands the rated-object column of Table~\ref{tab:cohorts}.
Propagation describes the public legacy loaders~\citep{carepd2025code}.
The step from the original annotated files to the released canonical files is not public; the released labels equal the original annotations record by record (Table~\ref{tab:lineage}), but how each original annotation was attached to its walks is documented only by these loaders.
In PD-GaM, one grade belongs to a whole gait-task video, turns included, and the segments extracted from that video can share it~\citep{adeli2026gaitgen,carepd2025code}.
In T-SDU-PD, an expert scored one recorded bout per day~\citep{sabo2020assessment,sabo2022estimating}, and sub-clips cut from one scored file may share its grade~\citep{carepd2025code}.
In 3DGait, one score is attached to each source video~\citep{carepd2025code}, recorded during a gait examination~\citep{wang2023video}, but the rater and the examination occasion are undocumented.
The sources name the instrument inconsistently.
The 3DGait source names the MDS-UPDRS~\citep{wang2023video}; the PD4T and T-SDU papers write UPDRS while citing the MDS revision~\citep{dadashzadeh2024pecop,sabo2020assessment}; BMCLab's paper reports a UPDRS-III gait item citing the 1987 scale, with MDS-style numbering elsewhere~\citep{shida2023public}, while CARE-PD describes MDS-UPDRS labels there~\citep{adeli2025carepd}; and a later paper calls all four targets item 29~\citep{filtjens2026assessment}.

\clearpage
\section{Movement-product provenance and sensitivity analyses}\label{app:lineage}
\setcounter{table}{0}
Table~\ref{tab:lineage} reports relationships among motion products, Table~\ref{tab:rootspeed} the speed-source sensitivity analysis, and Table~\ref{tab:c3x} the exploratory pretrained-encoder evaluation. The provenance analysis does not involve model fitting.

\begin{table}[!ht]
\centering\footnotesize\setlength{\tabcolsep}{3pt}
\caption{Agreement between original and processed motion representations. All 2,953 annotated canonical records were matched one-to-one to original records, with identical grades (including grade 3), medication states, and auxiliary fields. Per-step $r$ denotes the median correlation of step lengths; a trajectory is counted as matched when a single per-walk scale factor yields correlation at least 0.99 and relative ratio deviation at most 0.01. Speed agreement compares $S_{\mathrm{orig}}$ with canonical $S$.}
\label{tab:lineage}
\begin{tabular}{@{}lr>{\raggedright\arraybackslash}p{0.10\textwidth}>{\raggedright\arraybackslash}p{0.17\textwidth}>{\raggedright\arraybackslash}p{0.27\textwidth}>{\raggedright\arraybackslash}p{0.15\textwidth}@{}}
\toprule
Cohort & Records & Original file (releases) & Original to canonical: per-step $r$; walks matched & Original to release-1.3 encoder input & Speed: Spearman; median ratio\\
\midrule
3DGait & 90 & 1.0--4.0 & 0.9994; 0 & root channels do not follow the original path (0 of 90 walks match) & 0.9994; 1.002\\
BMCLab & 781 & 1.0--4.0 & 0.625; 0 & exact scaled copy of the original path in all compared walks & 0.9995; 1.001\\
PD-GaM & 1,701 & 3.0--4.0$^{\ast}$ & 0.989; 0 & 1,683 of 1,701 walks match the newer original (descriptive)$^{\ast}$ & 0.9998; 1.000\\
T-SDU-PD & 381 & 1.0--4.0 & 0.9989; 67 & root channels do not follow the original path (0 of 381 walks match) & 0.9995; 0.973\\
\bottomrule
\end{tabular}
\par\smallskip
\parbox{\textwidth}{\raggedright\scriptsize $^{\ast}$The release-1.3 PD-GaM inputs were made from the replaced original file of versions 1.0--2.0, which was not obtained; their comparison with the newer original crosses file versions and is descriptive. The derivation steps remain undocumented.}
\end{table}

\begin{table}[!ht]
\centering\footnotesize\setlength{\tabcolsep}{3pt}
\caption{Speed-source sensitivity (post hoc, source-only): four-cohort mean macro-F1 $M$ [95\% participant-cluster bootstrap CI, 2,000 draws shared by all arms, predictions fixed] and per-cohort points. Canonical rows reproduce the primary analysis. $S_{\mathrm{orig}}$ rows replace only the speed column by the same formula on the original trajectory; the 138 canonical pose columns are unchanged. Locked: original-speed arms refit the candidate selected for the corresponding canonical arm.}
\label{tab:rootspeed}
\begin{tabular}{@{}llllll@{}}
\toprule
Arm or contrast & $M$ & 3DGait & BMCLab & PD-GaM & T-SDU-PD\\
\midrule
$S$ & 0.596 [0.521, 0.652] & 0.677 & 0.633 & 0.642 & 0.431\\
$S_{\mathrm{orig}}$ & 0.578 [0.504, 0.632] & 0.645 & 0.587 & 0.635 & 0.447\\
$\SP$ & 0.412 [0.353, 0.453] & 0.281 & 0.475 & 0.462 & 0.431\\
$S_{\mathrm{orig}}{+}P$ & 0.404 [0.345, 0.444] & 0.264 & 0.484 & 0.445 & 0.421\\
\midrule
$\SP-S$ & $-0.183$ [$-0.240$, $-0.127$] & $-0.396$ & $-0.158$ & $-0.180$ & $+0.000$\\
$S_{\mathrm{orig}}{+}P-S_{\mathrm{orig}}$ & $-0.175$ [$-0.234$, $-0.116$] & $-0.381$ & $-0.102$ & $-0.190$ & $-0.026$\\
$\Delta\Delta$ & $+0.009$ [$-0.019$, $+0.039$] & $+0.014$ & $+0.055$ & $-0.010$ & $-0.026$\\
$S_{\mathrm{orig}}-S$ & $-0.017$ [$-0.041$, $+0.004$] & $-0.032$ & $-0.046$ & $-0.008$ & $+0.016$\\
$(S_{\mathrm{orig}}{+}P)-\SP$ & $-0.009$ [$-0.025$, $+0.007$] & $-0.017$ & $+0.009$ & $-0.018$ & $-0.010$\\
\midrule
Locked $S_{\mathrm{orig}}$ & 0.581 [0.506, 0.634] & 0.645 & 0.587 & 0.642 & 0.450\\
Locked $S_{\mathrm{orig}}{+}P-S_{\mathrm{orig}}$ & $-0.177$ [$-0.236$, $-0.118$] & $-0.381$ & $-0.102$ & $-0.197$ & $-0.028$\\
Locked $\Delta\Delta$ & $+0.006$ [$-0.020$, $+0.036$] & $+0.014$ & $+0.055$ & $-0.017$ & $-0.028$\\
\bottomrule
\end{tabular}
\end{table}

Before evaluating the original-speed comparisons, implementation consistency was checked against 505 archived primary-analysis summary values (maximum discrepancy 0; tolerance $10^{-5}$). All 2,953 original and canonical records matched in identity, labels, frame counts and rates, and body pose (within $10^{-4}$). Predefined coordinate and scale criteria were satisfied: the median horizontal share of trajectory length exceeded 0.90 in every cohort (0.966 for T-SDU-PD), and median speed ratios lay within [0.8, 1.25].
Balanced accuracy ($\Delta\Delta$ $+0.007$ [$-0.015$, $+0.035$]) and ordinal mean absolute error ($-0.019$ [$-0.051$, $+0.011$], lower is better) agreed with macro-F1.
Per-cohort $\Delta\Delta$ intervals were [$-0.079$, $+0.117$] (3DGait), [0.018, 0.096] (BMCLab), [$-0.034$, $+0.012$] (PD-GaM) and [$-0.052$, $+0.004$] (T-SDU-PD), unadjusted for the many contrasts examined.

\subsection{Exploratory frozen-encoder probe}\label{app:c3x}

\begin{table}[!ht]
\centering\footnotesize\setlength{\tabcolsep}{3pt}
\caption{Exploratory frozen-encoder probe on the 2,906 walks of 107 participants present in the release-1.3 encoder inputs: four-cohort mean macro-F1 or between-participant concordance [95\% participant-cluster bootstrap CI, 2,000 draws] and per-cohort points. $E$: frozen MoMask representation; $S_{\mathrm{in}}$: speed formula on the same input files; $S$: canonical speed on the same walks. Study-specific protocol; scores are not directly comparable with published benchmark scores.}
\label{tab:c3x}
\begin{tabular}{@{}llllll@{}}
\toprule
Arm or contrast & Four-cohort mean & 3DGait & BMCLab & PD-GaM & T-SDU-PD\\
\midrule
Uniform reference $\FU$ & 0.322 [0.306, 0.326] & 0.318 & 0.326 & 0.317 & 0.329\\
$S$ & 0.590 [0.516, 0.647] & 0.677 & 0.631 & 0.620 & 0.433\\
$S_{\mathrm{in}}$ & 0.404 [0.356, 0.435] & 0.099 & 0.604 & 0.586 & 0.328\\
$E$ & 0.288 [0.243, 0.321] & 0.103 & 0.388 & 0.347 & 0.313\\
$S_{\mathrm{in}}{+}E$ & 0.304 [0.258, 0.336] & 0.117 & 0.449 & 0.333 & 0.317\\
\midrule
$E-S_{\mathrm{in}}$ & $-0.117$ [$-0.152$, $-0.077$] & $+0.003$ & $-0.216$ & $-0.239$ & $-0.015$\\
$S_{\mathrm{in}}{+}E-S_{\mathrm{in}}$ & $-0.100$ [$-0.135$, $-0.065$] & $+0.018$ & $-0.154$ & $-0.253$ & $-0.011$\\
$S_{\mathrm{in}}-S$ & $-0.186$ [$-0.257$, $-0.118$] & $-0.577$ & $-0.028$ & $-0.034$ & $-0.106$\\
$E-S$ (comparator before amendment) & $-0.303$ [$-0.375$, $-0.228$] & $-0.574$ & $-0.244$ & $-0.273$ & $-0.120$\\
\midrule
Concordance, $E$ & 0.687 [0.628, 0.738] & 0.688 & 0.686 & 0.771 & 0.601\\
Concordance, $S_{\mathrm{in}}$ & 0.747 [0.693, 0.801] & 0.715 & 0.804 & 0.812 & 0.657\\
Concordance, $E-S_{\mathrm{in}}$ & $-0.060$ [$-0.105$, $-0.022$] & $-0.027$ & $-0.118$ & $-0.040$ & $-0.055$\\
\bottomrule
\end{tabular}
\end{table}

Across the fixed candidate configurations, every encoder score was below every input-speed score (0.287--0.331 against 0.420--0.438).
A source-code comparison with the published CARE-PD implementation~\citep{carepd2025code} indicates agreement in encoder architecture and weights, evaluation-mode representations, and temporal averaging. The published implementation was not independently executed in this comparison.
Our probe differs from the published benchmark in its normalization, temporal aggregation, downstream classification and evaluated grade range. For each outer fold, all walks were normalized using the released statistics computed from the other labelled cohorts and the unlabelled KIEL cohort. The frozen encoder representations were averaged over time, and downstream classifiers were selected from the six candidates using source-cohort validation.
Subsequent provenance checks confirmed agreement between the analyzed labels and original annotations. The cohort composition of the published leave-one-dataset-out MoMask evaluation could not be established.
The initial comparator was revised after a label-independent comparability test: speed-rank agreement between legacy and canonical representations was required to exceed 0.70 in each cohort, but reached 0.630 in 3DGait. The comparator was changed before evaluation labels were accessed.
The checkpoint is the file distributed with the benchmark code; its training origin is undocumented.
A target-supervised within-cohort reference with fixed logistic regression (points only) gave 0.477 for $E$ and 0.573 for $S_{\mathrm{in}}$.

\end{document}